\pdfoutput=1
\documentclass[10pt]{s2treport}

\usepackage[utf8]{inputenc}
\usepackage{amsmath,amssymb}
\usepackage{array}
\usepackage{makecell}
\usepackage{tikz}
\usetikzlibrary{arrows.meta,positioning,fit,shapes.geometric}
\usepackage{pgfplots}
\pgfplotsset{compat=1.18}
\usepackage{enumitem}
\setlist{itemsep=1pt,topsep=3pt}
\usepackage{url}
\definecolor{s2tblue}{HTML}{1D5FB4}
\definecolor{s2tteal}{HTML}{0D9488}
\definecolor{s2tindigo}{HTML}{5B5EA6}
\definecolor{s2tband}{HTML}{EBF2FA}
\definecolor{s2talert}{HTML}{C0392B}
\definecolor{s2talertbg}{HTML}{FDF2F2}
\definecolor{s2tcleanbg}{HTML}{EAF7F5}

\newcommand{\cmd}[1]{\texttt{\textbackslash #1}}
\newcommand{\ci}[2]{$[#1,\allowbreak\,#2]$}
\newcommand{\expcdm}{\mbox{ExpRate@CDM}}
\colorlet{s2tnew}{black}
\newcommand{\new}[1]{{\color{s2tnew}#1}}

\title{Small First, Large on Demand:\newline
  {\LARGE Real-Time Formula Recognition with a Multimodal LLM Cascade}}
\subtitle{screen2tex Technical Report}
\hypersetup{pdftitle={Small First, Large on Demand: Real-Time Formula Recognition with a Multimodal LLM
  Cascade}, pdfsubject={screen2tex Technical Report}, pdfauthor={Wei Zhuo}}
\author{Wei Zhuo}
\affiliation{Nanyang Technological University}
\logo{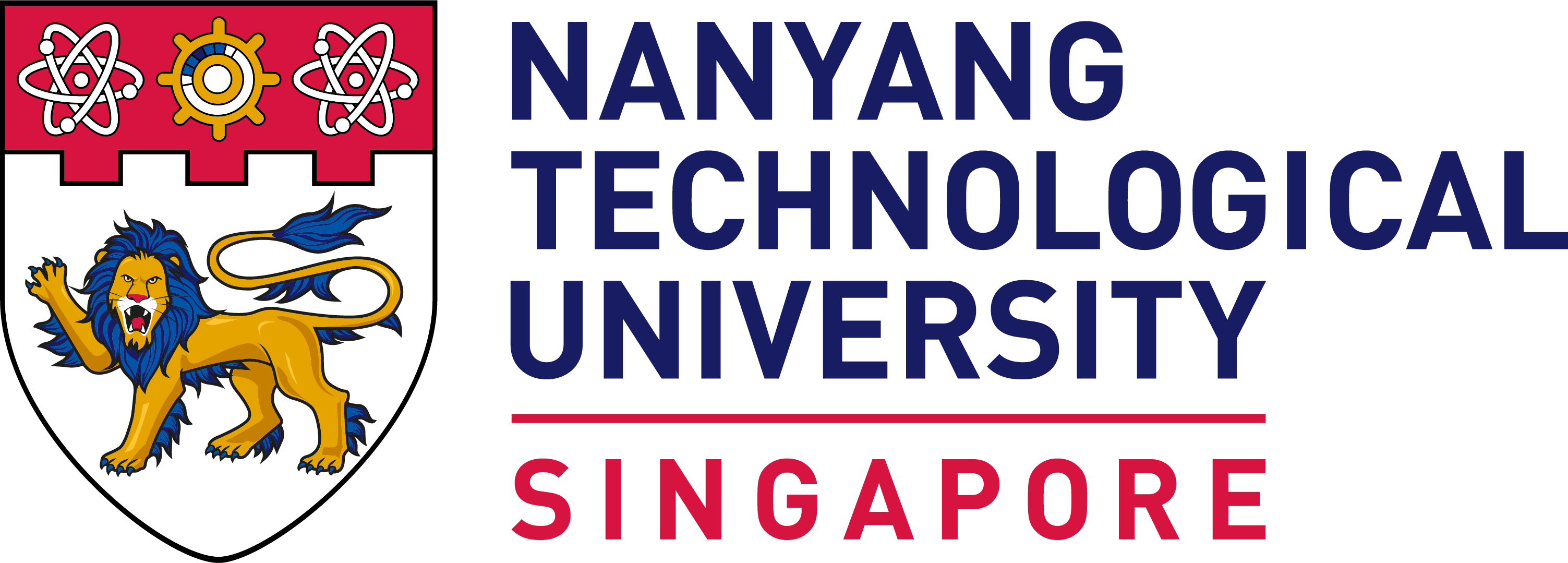}
\abstract{Converting screenshots or photographs of typeset and handwritten formulas into editable LaTeX on personal
devices is a recurring task for researchers, students, and engineers. Practical adoption demands sub-second
latency on laptop CPUs without sending images off device, alongside high accuracy across varied typography
and handwriting. We present screen2tex, a local formula recognition system built around a confidence-routed
cascade. Every input runs first on the CPU through a compact quantized encoder-decoder student model using
verified blockwise parallel decoding for speed, a repetition guard, and integrated LaTeX syntax repair. On
desktops with a local GPU, a calibrated confidence estimator selectively escalates uncertain predictions to
an on-device multimodal large language model (MLLM) teacher under a fixed latency
deadline. Rather than relying on teacher distillation, both models
train directly on ground-truth labels from a unified offline data engine spanning synthetic browser and slide
renderings, real scientific page crops localized via paired standard and color-coded compilations, and
simulated handwritten captures. To stabilize training across
mixed-domain batches and handle complex expressions, we combine group normalization, tight foreground
cropping, and targeted long-formula training data. For reliable evaluation, we introduce a pixel-level
render-exact metric alongside standard visual matching to catch font and structural errors, and we audit
public benchmarks and open recognizers for data leakage to isolate uncontaminated test splits. On a laptop
CPU, the 104.4M-parameter student achieves 0.51\,s 95th-percentile end-to-end
latency, delivers strong typeset accuracy, and surpasses open document-parsing MLLMs an order of
magnitude larger on every public handwriting
benchmark.
Selective GPU escalation yields further accuracy gains across both typeset and handwritten
formulas. We publicly release the
quantized student weights on Hugging Face.
}
\date{December 2026}
\metadata{Weights (104.4M)}{\href{https://huggingface.co/wei2hu0/screen2tex-student-104m}{\texttt{huggingface.co/wei2hu0/screen2tex-student-104m}}}
\metadata{Weights (20.9M)}{\href{https://huggingface.co/wei2hu0/screen2tex-student}{\texttt{huggingface.co/wei2hu0/screen2tex-student}}}
\metadata{Software}{\href{https://github.com/JhuoW/OpenMathpix}{\texttt{github.com/JhuoW/OpenMathpix}}}
\correspondence{\email{wei.zhuo@ntu.edu.sg}}

\begin{document}

\maketitle

\section{Introduction}
\label{sec:intro}

Transcribing mathematical expressions from web pages, PDF documents, presentation slides, or handwritten notes into editable LaTeX is a recurring workflow for researchers, students, and engineers. A practical local recognizer must satisfy two competing requirements at once. Responses must arrive well within a second on an ordinary laptop CPU while keeping every image strictly on the user's machine, and the generated LaTeX must be visually accurate without manual editing across both digital typography and handwriting. Multimodal large language models (multimodal LLMs) built for document parsing, including GLM-OCR \citep{glmocr} and PaddleOCR-VL \citep{paddleocrvl}, achieve strong formula accuracy, yet at roughly one billion parameters they require GPU acceleration for interactive speed. Executed on four CPU cores, an 8-bit quantized build of our fine-tuned GLM-OCR requires 10.44\,s at the 95th percentile (p95) on our latency benchmark, while PaddleOCR-VL-1.6 requires 61.47\,s (Section~\ref{sec:res-latency}). Conversely, dedicated compact recognizers such as TexTeller \citep{texteller}, Pix2Text Mathematical Formula Recognition (MFR)~1.5 \citep{pix2text}, and the browser-oriented 20M-parameter Texo \citep{texo} target local CPU inference, yet existing local tools either exceed 1.5\,s latency budgets on complex formulas or lose substantial accuracy on handwritten inputs.

We introduce screen2tex, a local formula recognition system structured as a confidence-routed cascade that runs a compact student model first and invokes a larger teacher model only on demand (Figure~\ref{fig:system}). A fine-tuned GLM-OCR checkpoint serves as the teacher. A 104.4M-parameter encoder-decoder student, selected through a systematic capacity and data scaling study and trained directly on ground-truth labels rather than on teacher pseudo-labels, handles every input on the CPU and operates completely standalone on laptops. On desktops equipped with an NVIDIA GPU, predictions whose calibrated confidence falls below a learned threshold are escalated to the locally served quantized GGUF (GPT-Generated Unified Format) teacher under a strict latency deadline. Throughout this report, typeset and handwritten formulas are evaluated separately using dedicated development sets for design decisions and held-out public benchmarks for reporting.

\begin{figure}[tbp]
\centering
\includegraphics[width=\linewidth]{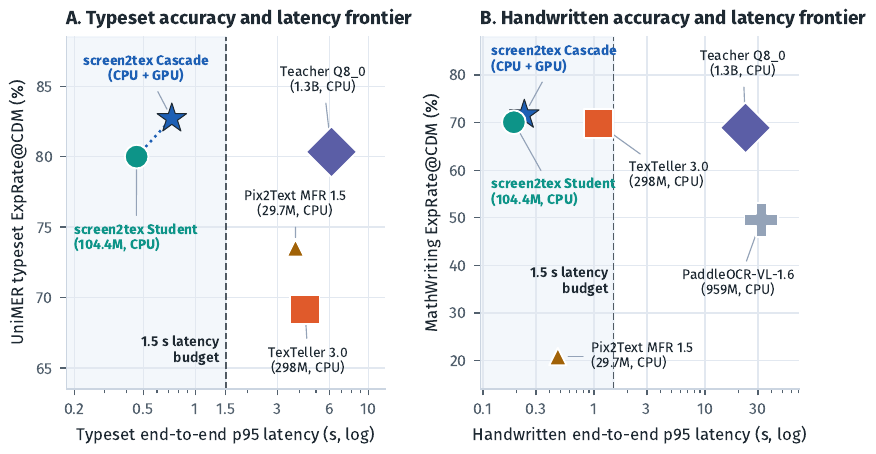}
\caption{Headline accuracy and latency frontier for screen2tex. Panel~A plots clean-pool UniMER typeset \expcdm{} (\%, higher is better) against typeset end-to-end p95 latency on a logarithmic scale (four pinned CPU cores for local models, plus GPU escalation for the cascade). Panel~B plots MathWriting \expcdm{} against handwritten end-to-end p95 latency on identical cores, with marker area scaled to parameter count and the 1.5\,s latency budget shaded. In both domains, screen2tex occupies the top-left frontier well inside the 1.5\,s budget.}
\label{fig:headline}
\end{figure}

\paragraph{Results in brief.} Figure~\ref{fig:headline} summarizes the accuracy and efficiency frontier achieved by screen2tex. On four pinned CPU cores emulating a laptop, the 104.4M-parameter student completes full end-to-end recognition from raw image bytes to validated LaTeX at a p95 latency of 0.419\,s, running 7.8 to 9.8 times faster than Pix2Text MFR~1.5 and TexTeller~3.0 on the exact same cores and inputs, where both baselines exceed 1.5\,s on long typeset expressions. Evaluated directly on an Intel Core i9-12900K consumer laptop with four threads, the student achieves a p95 latency of 0.508\,s. Across all seven public handwriting benchmarks, the student alone outperforms GLM-OCR, PaddleOCR-VL-1.6, and PaddleOCR-VL-1.8, and the GPU-assisted cascade contributes an additional 1.6 to 2.5 percentage points. On public test pools verified free of training contamination, the cascade leads TexTeller~3.0 by 13.53 points and Pix2Text MFR~1.5 by 9.20 points on typeset expressions, and surpasses all three open local recognizers on handwriting. Scaling the student from 20.9M to 104.4M parameters with enriched long-formula data raises printed accuracy at every capacity step (Section~\ref{sec:res-scaling}), adding 16.95 points on UniMER CPE and 19.91 points on formulas exceeding 150 tokens while remaining within one third of the latency budget. \new{Inside the OpenMathpix desktop application, the student also holds up under the capture conditions that benchmark images leave out. It reads 85.0\% of dark-theme captures on which TexTeller~3.0 reads none, returns the bare formula for 64.4\% of equations captured together with their number, which TexTeller~3.0 keeps in every output, and reads all 30 formulas placed in otherwise empty whole-screen captures (Section~\ref{sec:deploy-robust}).}

\paragraph{Design objectives.} Four engineering objectives guided every architectural, data, and deployment decision throughout this work, and Section~\ref{sec:res-status} summarizes our empirical achievements against each one.
\begin{enumerate}
  \item \textbf{Interactive local CPU latency.} Deliver end-to-end CPU inference with p95 latency within 1.5\,s on consumer laptops, measuring the complete path from raw image bytes in memory through decoding, resizing, model inference, and syntax verification.
  \item \textbf{Strong accuracy against open local recognizers and multimodal LLMs.} Maximize exact visual match (\expcdm{}) across both typeset and handwritten formulas on uncontaminated public test splits, evaluated under a single standardized harness with paired bootstrap confidence intervals.
  \item \textbf{Broad input modality coverage.} Maintain reliable recognition across real-world scenarios spanning academic PDF page crops, synthetic web and slide renderings, screen captures, digital ink, and handwritten photographs.
  \item \textbf{High syntactic and decoding reliability.} Guarantee valid, immediately renderable LaTeX output through in-process KaTeX validation and automated repair while preventing repetitive generation loops via an online repetition guard.
\end{enumerate}

\paragraph{Contributions.} We organize our contributions across four pillars.
\begin{itemize}
  \item \textbf{Local-first multimodal cascade.} A 104.4M-parameter INT8 Open Neural Network Exchange (ONNX) student executes locally on CPU using verified blockwise parallel decoding, a repetition guard, and integrated KaTeX syntax validation and repair. On GPU-equipped desktops, an out-of-fold calibrated logistic regression estimator routes uncertain predictions to a locally served 1.3B-parameter quantized GGUF teacher bounded by a hard 1.45\,s deadline (Section~\ref{sec:system}).
  \item \textbf{Unified offline data engine.} Our data pipeline renders formulas across browser, PDF, and slide styles with held-out fonts, rasterizers, and color themes reserved for testing. It extracts 281,173 clean formula crops from real arXiv pages via dual color-coded compilation without manual bounding-box annotation, integrates realistic handwritten capture augmentations, and enforces strict decontamination against all evaluation splits (Section~\ref{sec:data}).
  \item \textbf{Training, scaling, and reinforcement learning recipe.} Replacing BatchNorm with GroupNorm eliminates checkpoint instability induced by length-sorted mixed-domain batches, tight foreground cropping concentrates pixel resolution on ink regions, and width-scaled peak learning rates accelerate cross-attention convergence across our 20.9M to 104.4M scaling study. We also demonstrate empirically why reinforcement learning with a Character Detection Matching (CDM) reward sharpens sampling distributions without moving deterministic greedy predictions (Section~\ref{sec:training}).
  \item \textbf{Evaluation methodology and baseline leakage audit.} We introduce a pixel-level render-exact companion metric that catches font-style and script-scope discrepancies missed by CDM, isolate scorer timeouts from genuine recognition errors, quantify label-convention effects, and conduct a four-check leakage audit isolating uncontaminated public test splits from memorized baseline scores (Sections~\ref{sec:eval} and~\ref{sec:leakage}).
\end{itemize}

\paragraph{Compute and release.} All training and evaluation ran on a single workstation equipped with three 96\,GB NVIDIA RTX PRO 6000 Blackwell GPUs and a 32-core AMD Threadripper PRO 7975WX processor. The final teacher supervised fine-tuning run completed in 9.0\,h across three GPUs, totaling 27.0 GPU-hours, and the shipped 104.4M student trained for 24\,h on one GPU, totaling 24.0 GPU-hours. These compute figures report wall-clock GPU-hours for the final production training runs. Both the 104.4M and 20.9M quantized student checkpoints are publicly released on Hugging Face alongside integration into the open-source OpenMathpix desktop application (Section~\ref{sec:deploy}).

\section{System Overview}
\label{sec:system}

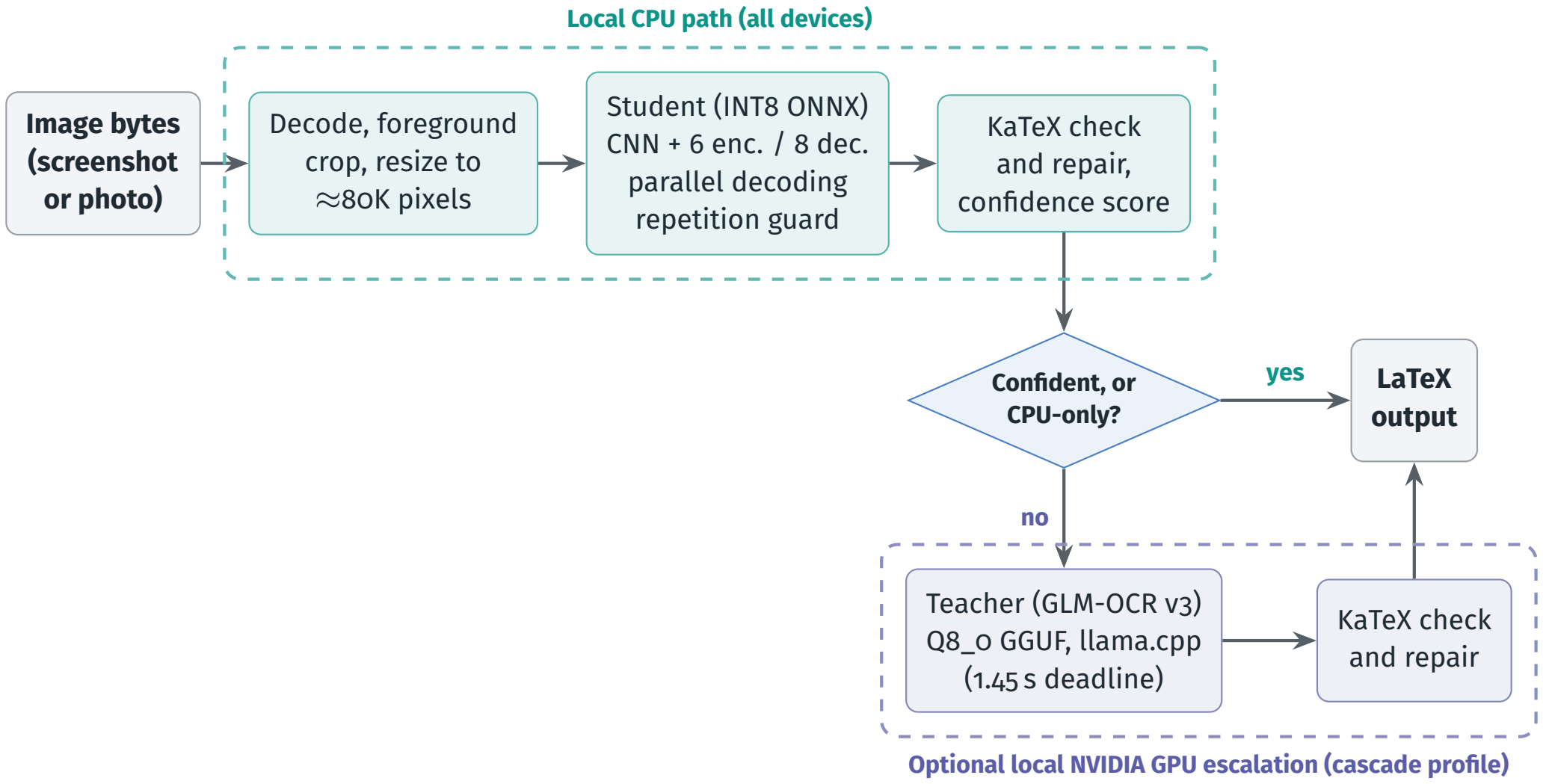
\begin{figure}[tbp]
\centering
\begin{tikzpicture}[
  font=\footnotesize\sffamily,
  box/.style={draw=reportfg!45, rounded corners=3pt, align=center, inner sep=5pt, minimum height=1.08cm, text=reportfg},
  cpu/.style={box, fill=s2tteal!10, draw=s2tteal!70},
  gpu/.style={box, fill=s2tindigo!10, draw=s2tindigo!75},
  io/.style={box, fill=reportbg, draw=reportfg!45, font=\footnotesize\sffamily\bfseries},
  dec/.style={draw=s2tblue!80, diamond, aspect=2.3, align=center, inner sep=1.5pt, fill=s2tband, font=\scriptsize\sffamily\bfseries, text=reportfg},
  arr/.style={-{Stealth[length=2.1mm,width=1.6mm]}, thick, draw=reportfg!75},
  node distance=0.52cm and 0.42cm]
  \node[io]  (in)   {Image bytes\\(screenshot\\or photo)};
  \node[cpu, right=of in]  (pre)  {Decode, foreground\\crop, resize to\\$\approx$80K pixels};
  \node[cpu, right=of pre] (stu)  {Student (INT8 ONNX)\\CNN + 6 enc. / 8 dec.\\parallel decoding\\repetition guard};
  \node[cpu, right=of stu] (chk)  {KaTeX check\\and repair,\\confidence score};
  \node[dec, below=0.88cm of chk] (q) {Confident, or\\CPU-only?};
  \node[io, right=1.15cm of q] (out) {LaTeX\\output};
  \node[gpu, below=0.88cm of q] (tea) {Teacher (GLM-OCR v3)\\Q8\_0 GGUF, llama.cpp\\(1.45\,s deadline)};
  \node[gpu] (chk2) at (out |- tea) {KaTeX check\\and repair};
  \draw[arr] (in) -- (pre);
  \draw[arr] (pre) -- (stu);
  \draw[arr] (stu) -- (chk);
  \draw[arr] (chk) -- (q);
  \draw[arr] (q) -- node[above, font=\scriptsize\sffamily\bfseries, text=s2tteal]{yes} (out);
  \draw[arr] (q) -- node[left, font=\scriptsize\sffamily\bfseries, text=s2tindigo]{no} (tea);
  \draw[arr] (tea) -- (chk2);
  \draw[arr] (chk2) -- (out);
  \node[draw=s2tteal!65, dashed, thick, rounded corners=4pt, fit=(pre)(stu)(chk), inner sep=6pt,
        label={[font=\scriptsize\sffamily\bfseries, text=s2tteal]above:Local CPU path (all devices)}] {};
  \node[draw=s2tindigo!70, dashed, thick, rounded corners=4pt, fit=(tea)(chk2), inner sep=6pt,
        label={[font=\scriptsize\sffamily\bfseries, text=s2tindigo]below:Optional local NVIDIA GPU escalation (cascade profile)}] {};
\end{tikzpicture}
\caption{End-to-end runtime architecture of screen2tex. Under the CPU-only profile, laptops execute the quantized student model, syntax check, and repair entirely on CPU. Under the GPU-assisted cascade profile, desktops route low-confidence predictions to the locally served quantized teacher while enforcing a strict 1.45\,s deadline from image arrival, retaining the student output if the deadline expires (Section~\ref{sec:res-latency}). Any prediction that fails initial KaTeX parsing passes through deterministic syntax repair before returning.}
\label{fig:system}
\end{figure}

The screen2tex runtime executes entirely on the user's own hardware without external network calls. Every input first passes through a compact student recognizer running on the CPU, while GPU-equipped desktops selectively escalate low-confidence predictions to a locally served multimodal LLM teacher (Figure~\ref{fig:system}). Below we trace a formula image step by step through this deployment inference pipeline and explain the rationale behind each architectural choice.

\paragraph{Deployment profiles.} We target two practical hardware tiers. The \emph{CPU-only profile} represents an ordinary laptop running the student model standalone. The \emph{GPU-assisted cascade profile} represents a desktop with an NVIDIA GPU that adds on-demand teacher escalation. Our interactive latency target of 1.5\,s at p95 governs the entire wall-clock execution path from raw image bytes in memory to the final validated LaTeX string. For controlled cross-system comparison, we benchmark the CPU-only profile on four pinned workstation cores using four ONNX Runtime threads and validate the same runtime directly on a consumer laptop, while the GPU-assisted cascade profile serves the teacher on a single local GPU.

\paragraph{Foreground cropping and preprocessing.} Incoming image bytes are decoded and oversized inputs, such as 12-megapixel smartphone photographs, are promptly downscaled. The image is then converted to grayscale, tightly cropped to its foreground ink bounding box, and resized while preserving aspect ratio to an area budget of approximately 80K pixels, with upscaling capped at $3\times$, a minimum height of 32\,px, and a maximum width of 1,600\,px. Finally, the image is padded to a multiple of 16 pixels using its own estimated background intensity. When the background is non-uniform, such as on ruled paper or unevenly lit camera photos, the cropping box automatically expands back to the full frame so no ink strokes are clipped. Focusing the fixed pixel budget directly on the expression rather than empty margins yields pronounced gains on scanned handwritten pages, where formulas frequently occupy only a small central region (Section~\ref{sec:student}).

\paragraph{Student architecture.} The student follows a compact vision encoder-decoder architecture tailored for low-latency CPU execution. A residual convolutional neural network (CNN) equipped with 8-group GroupNorm \citep{groupnorm} and channels progressing from 64 to 512 downsamples the input image to stride 16. A $1\times 1$ linear projection maps visual features to width 640, adds two-dimensional sinusoidal positional encodings, and feeds six Transformer encoder layers. The autoregressive decoder consists of eight pre-LayerNorm Transformer layers of width 640 with 10 attention heads, a feed-forward width of 2,560, a self-attention key-value (KV) cache, tied input and output token embeddings, and learned positional embeddings supporting up to 1,024 tokens. To accelerate autoregressive generation, two lightweight multi-token prediction heads \citep{mtp} forecast tokens two and three positions ahead in parallel with the primary next-token head. The shipped student totals 104.4M parameters and uses a domain-specific 1,003-token vocabulary constructed from KaTeX macros with math-mode whitespace omitted. We first validated the architectural recipe on a 20.9M-parameter variant using width 384, three encoder layers, and four decoder layers (Section~\ref{sec:student}) before selecting the 104.4M configuration through our capacity and data scaling study (Section~\ref{sec:res-scaling}).

\paragraph{Quantization export and blockwise parallel decoding.} We export the visual encoder and the KV-cached decoder step as separate ONNX graphs executed through ONNX Runtime \citep{onnxruntime} at batch size 1. Matrix-multiplication weights are quantized to 8-bit integers (INT8) with dynamic per-step activation scaling, whereas convolutional layers and normalization operations remain in 32-bit floating point (FP32) to preserve fine spatial detail. Inference employs greedy blockwise parallel decoding with exact verification \citep{blockwise}. At each step, the two multi-token heads draft candidate tokens for positions $t+2$ and $t+3$, and the primary head evaluates the proposed block in a single forward pass, accepting draft tokens strictly where its own argmax matches. In exact arithmetic this produces outputs identical to standard greedy decoding while reducing the number of serial decoder calls. On the 20.9M student, blockwise parallel decoding reduced emulated CPU p95 latency by 26\% relative. Because INT8 activation rounding can introduce tiny numerical differences across verified blocks, we explicitly verify INT8 quantization parity against FP32 batch-size-1 inference for every exported checkpoint (Section~\ref{sec:student}).

\paragraph{Repetition guard, syntax validation, and deterministic repair.} An online repetition guard monitors the token stream during generation. It terminates decoding immediately if any repeating token motif spans at least 256 metric tokens or if 16 consecutive horizontal spacing commands appear. Any terminated sequence is logged as a runaway generation. Tested across roughly 45,000 teacher outputs, the repetition guard intervened on three genuine infinite loops in UniMER CPE with zero false triggers. Immediately after decoding completes, an in-process KaTeX \citep{katex} parser checks syntactic validity inside the timed inference budget. Whenever parsing fails, a deterministic repair cascade applies four conservative rewrites in sequence, normalizing text-mode accents, converting \texttt{split} environments into \texttt{aligned}, balancing \cmd{left} and \cmd{right} delimiters within each group or table cell, and closing unclosed brace groups. The runtime returns the first variant accepted by KaTeX, falling back to the raw prediction if none parses. On the development sets, deterministic repair raised the 20.9M student's typeset render validity from 99.45\% to 99.70\% and increased \expcdm{} by 0.10 points. Importantly, cascade confidence scoring inspects the validity flag of the unrepaired prediction so that initial syntax errors reliably inform escalation.

\paragraph{Calibrated confidence estimation and GPU escalation.} Under the GPU-assisted cascade profile, a logistic regression classifier estimates the probability that the student's output is exactly correct using seven zero-overhead features already computed during decoding. These features are the mean token log-probability, the minimum token log-probability, the fraction of tokens with probability below 0.5, the logarithm of the output token length, the residual between output length and a linear fit to the input aspect ratio, the raw KaTeX validity flag, and the runaway indicator. Fitted via 5-fold cross-fitting on the development sets, the classifier achieves an out-of-fold area under the receiver operating characteristic curve (AUC) of 0.81 on typeset formulas and 0.80 on handwriting, with expected calibration error (ECE) of 0.06 and 0.12 respectively. The three largest standardized coefficients are 0.58 for minimum token log-probability, 0.42 for mean token log-probability, and $-0.21$ for log output length. Whenever estimated confidence falls below a single global threshold of 0.791, selected to maximize the mean of typeset and handwritten \expcdm{}, the input is escalated to the teacher. Adopting separate oracle domain thresholds would add only 0.17 points on typeset inputs and zero on handwriting, confirming that a unified threshold performs cleanly without requiring a separate domain classifier.

\paragraph{Local quantized teacher and hard deadline.} The teacher is our supervised fine-tuned GLM-OCR v3 model (Section~\ref{sec:sft}), converted with llama.cpp \citep{llamacpp} into Q8\_0 GGUF format for both its language backbone and vision projector and served locally via \texttt{llama-server} with single-slot greedy decoding. Q8\_0 quantization matches full bfloat16 (BF16) precision on the development sets, staying within 0.05 points on handwriting and matching exactly on typeset formulas. On our workstation GPU, warm teacher execution follows a predictable linear latency profile of $16\,\mathrm{ms} + 0.054\,\mathrm{ms}$ per image token plus $1.24\,\mathrm{ms}$ per output token. The cascade streams teacher tokens incrementally and closes the request at a hard deadline of 1.45\,s after image arrival, immediately returning the already validated student prediction if the teacher has not completed (Section~\ref{sec:res-latency}). This bounded-deadline protocol guarantees interactive responsiveness even on exceptionally dense expressions.

\section{Data Engine}
\label{sec:data}

A formula recognizer intended for real desktop screens must interpret the exact same mathematical expression whether it is rendered by a web browser, a PDF viewer, a presentation slide deck, a digital note application, or pen and paper. Our offline data engine generates this visual diversity systematically before training begins. Every training example is rendered or extracted into WebDataset shards paired with structured JSON metadata recording the canonical label, domain, source corpus, normalizer version, and rendering parameters. Because all synthesis occurs offline, training loops incur zero rendering overhead and every training shard remains fully auditable.

\subsection{Data Sources}

Table~\ref{tab:sources} summarizes every training corpus incorporated into the data engine together with its domain and extracted content. Public benchmark test splits are strictly isolated from training, hyperparameter tuning, filtering, and checkpoint selection, and all modeling decisions rely exclusively on our development sets. Labels derived from external tools, such as the screen-capture subset of UniMER-Test, serve solely for evaluation.

\begin{table}[htbp]
\centering
\small
\begin{tabular}{@{}p{4.6cm}p{2.4cm}p{7.8cm}@{}}
\toprule
\textbf{Source} & \textbf{Domain} & \textbf{Content used} \\
\midrule
latex-formulas-80M \citep{latex80m} (text) & Typeset & Canonical LaTeX strings rendered through our multi-engine screen pipeline \\
arXiv papers & Typeset & Real scientific pages compiled from open-access source archives \\
UniMER-1M \citep{unimernet} & Typeset & Printed formula images (embedded handwriting bitmaps excluded) \\
MathWriting \citep{mathwriting} & Handwritten & Human and synthetic online ink trajectories, training split \\
CROHME 2019 and 2023 \citep{crohme2023} & Handwritten & Training inks, artificial inks, and offline scans \\
HME100K \citep{hme100k} & Handwritten & Real-world handwritten photographs, training split \\
\bottomrule
\end{tabular}
\caption{Training corpora integrated into the screen2tex data engine. The handwritten portion of latex-formulas-80M is excluded entirely because our leakage audit confirms that it contains public test splits (Section~\ref{sec:leakage}).}
\label{tab:sources}
\end{table}

\subsection{Typeset Formula Synthesis and Real Page Extraction}

\paragraph{Multi-engine screen renderers.} Two complementary rendering backends transform canonical LaTeX strings into realistic desktop captures. The browser backend renders expressions through KaTeX and MathJax across multiple font families inside headless Chromium, spanning font sizes from 12 to 32\,px and device pixel ratios of 1, 1.25, 1.5, and 2. The document backend compiles LaTeX to PDF using Latin Modern, newtx, Libertinus, or STIX Two typefaces and rasterizes pages with poppler at 96 to 250\,dpi. Rendered crops are drawn under light, dark, GitHub-dark, and gray themes, resampled through varied interpolation filters, and compressed as JPEG or WebP at quality levels from 35 to 95. To mirror authentic screenshot conditions, 35\% of typeset samples receive one or two realistic screen artifacts, including text-selection highlights, adjacent equation numbers omitted from the target label, neighboring prose fragments, sub-pixel color fringes, or mild optical blur. Several rendering settings are strictly withheld from training and reserved for out-of-distribution evaluation, specifically the Fira Math and Euler fonts, MathJax's Fira typeface, the MuPDF rasterizer, and the solarized and sepia color themes.

\paragraph{Targeted error-category oversampling.} Diagnostic analysis of base recognizers revealed recurring difficulty across four structural classes, which we deliberately oversample during shard generation. Within the retained latex-formulas-80M renders, visually confusable glyphs represent 29.7\%, explicit font-style commands 44.0\%, mathematical accents 20.7\%, and aligned multi-line arrays 5.1\%, compared with natural pool frequencies of roughly 23\%, 35\%, 15\%, and 3.5\%. Compact, lower-resolution Computer Modern renders further mirror classic academic paper crops. Renders whose effective font height falls below 9\,px are visually illegible, removing 25,329 renders automatically.

\paragraph{Real scientific pages via dual color-coded compilation.} Authentic document crops come from open-access arXiv papers retrieved through arXiv's Open Archives Initiative Protocol for Metadata Harvesting (OAI-PMH) interface and e-print archive. We partition 19,698 papers submitted between September and December 2026 strictly at the paper level into 1,886 development papers and 17,812 training papers. Rather than relying on heuristic layout detectors or manual bounding-box annotation, we compile every TeX source twice. The first pass produces the clean document page exactly as typeset. The second pass instruments every mathematical expression with a distinct RGB color identifier. Comparing the color-masked page against the clean render locates every inline and display formula box with pixel precision. Crops are retained only when their foreground ink matches the clean page verbatim, and any expression appearing on a line with TeX compilation errors is discarded. Pages are rasterized between 72 and 192\,dpi with sub-glyph crop margins to mimic tight user selections. Processing 1,479 training papers yielded 281,173 verified formula crops across 698 cleanly compiled papers, after removing 104,871 formulas overlapping evaluation sets or the reserved pool and 17,191 formulas outside KaTeX syntax.

\paragraph{Presentation slides, sans-serif math, and short expressions.} Presentation frameworks such as Beamer typeset mathematics in sans-serif faces, which frequently cause standard recognizers to emit spurious \cmd{mathsf} wrappers. Beginning with teacher v3, we add 50,134 standalone renders in Computer Modern Bright (\texttt{cmbright}) and Beamer's default math font alongside 37,580 crops from \texttt{cmbright} articles and Beamer slide decks. Formulas containing explicit style switches (\cmd{mathsf}, \cmd{mathrm}, \cmd{operatorname}, \cmd{rm}, or \cmd{sf}) are excluded from sans-serif rendering so style annotations remain visually unambiguous. We further generate 131,404 synthetic page crops by embedding latex-formulas-80M expressions inside filler-text PDF documents. Because compact formulas of at most 5 metric tokens originally constituted just 1.5\% of our synthetic renders, we supplement the corpus with 59,998 renders covering 20,061 short formulas and 40,000 short UniMER-1M crops, sampling short expressions up to 20\% of the typeset mixture.

\subsection{Handwritten Formula Augmentation}

Online digital ink trajectories from MathWriting, spanning both human and synthetic samples, and training and artificial inks from CROHME are rasterized with randomized stroke width, anti-aliasing, and ink color onto plain white, textured paper, or dark note-taking canvases. For 40\% of paper-background inks, a physical capture simulator adds ruled or grid lines behind the handwriting, paper grain, uneven illumination, directional shadow bands, mild perspective warp, defocus blur, and JPEG compression at quality 40 to 90. Offline handwritten imagery combines CROHME organizer renders, OffHME scans, and real camera photographs from the HME100K training split. All synthetic ink trajectories come directly from MathWriting and CROHME rather than from custom stroke generators.

\subsection{Canonical LaTeX Normalizer and Label Conventions}

Every reference label and model prediction passes through a single deterministic LaTeX normalizer prior to evaluation, and each stored shard records the exact normalizer version applied. Every rewrite rule is verified by visual rendering before and after normalization so mathematical appearance stays invariant unless explicitly designated as spacing-only.
\begin{itemize}
  \item \textbf{Version v0.3} removes outer math-mode delimiters and standardizes token whitespace.
  \item \textbf{Version v0.4} converts LaTeXML-style sized delimiters such as \cmd{big\{(\}} into standard LaTeX syntax \cmd{big(}. Although KaTeX parses the braced form, \texttt{pdflatex} and therefore CDM reject it, affecting roughly 3\% of raw latex-formulas-80M labels.
  \item \textbf{Version v0.5 (spacing canonicalization)} removes leading horizontal spacing at the start of a line, strips trailing spacing at the end of an expression, and collapses consecutive spacing commands into their single widest member. Eliminating repeated spacing macros from training targets directly prevented repetitive spacing-command loops observed during early teacher training (Section~\ref{sec:sft}). Applying v0.5 updated 41,101 of 1,206,264 stored labels while leaving all images untouched.
\end{itemize}
Target strings encode pure mathematical content only. Equation numbers, \cmd{tag}, \cmd{label}, and sentence punctuation adjacent to inline page formulas are stripped cleanly, and any formula rejected by KaTeX is excluded. CROHME InkML ground truth is converted through a fixed deterministic mapping that normalizes delimiters, splits concatenated macros such as \cmd{leqy}, and replaces MathJax-only commands, while HME100K labels are retained in their canonicalized form.

\subsection{Reserved Evaluation Pool, Held-Out Factors, and Quality Control}

Prior to generating any training shard, we set aside a disjoint pool of 10,000 formulas from latex-formulas-80M exclusively for evaluation. Every training pipeline removes any formula whose normalized key matches this reserved pool or any evaluation split (Section~\ref{sec:leakage}). Both the 1,998-item synthetic typeset development set \texttt{dev\_typeset\_v1} and the 1,989-item frozen synthetic test set render each sample using at least one held-out font, rasterizer, or color theme. The 1,962-item handwritten development set \texttt{dev\_hand\_proxy\_v1} merges the official validation splits of MathWriting and CROHME 2023. The real-page development set \texttt{dev\_typeset\_pdfcrop\_v2} comprises 2,000 crops harvested from 153 held-out development papers with zero formula overlap against training data, the reserved pool, or public test sets. Every data build undergoes manual visual verification via randomized contact sheets. The initial full dataset build produced 1,206,264 packaged samples at 205 samples/s across 20 CPU workers.

\section{Training}
\label{sec:training}

Both tiers of the screen2tex cascade train directly on ground-truth labels from our unified data engine. The teacher is a fine-tuned multimodal LLM that establishes high accuracy across complex expressions and powers GPU escalation, whereas the student is a compact encoder-decoder model engineered for sub-second local CPU recognition on every machine.

\subsection{Teacher Supervised Fine-Tuning}
\label{sec:sft}

\paragraph{Base model selection.} Prior to full-scale training, we conducted a controlled pilot comparing GLM-OCR and PaddleOCR-VL-1.6 on the exact same 59,992 samples over one epoch of 624 steps on one GPU each, preserving each model's native prompt, formatting, and image preprocessing. On the development sets, the two backbones tied on \expcdm{}, differing by only 0.10 points on typeset and 0.92 points on handwriting, while GLM-OCR achieved a decisive 6.41-point lead on pixel-level render-exact match for typeset formulas. A subsequent pilot with PaddleOCR-VL-1.8 gained roughly 2 points on \expcdm{} across both domains while trailing by 4.80 points on render-exact typeset match. Because our pre-registered selection rule required concurrent improvement on both metrics, we adopted GLM-OCR \citep{glmocr} as our teacher backbone.

\paragraph{Fine-tuning recipe.} We fine-tune all parameters of GLM-OCR, including its vision encoder, using data parallelism across three GPUs with BF16 autocast, FP32 master weights, scaled dot-product attention (SDPA), and gradient checkpointing. Training runs for one epoch at an effective batch size of 252 with a peak learning rate of $10^{-5}$, cosine decay, and 3\% linear warmup. Inputs use the backbone's native prompt (\texttt{Formula Recognition:}) with target lengths capped at 4,096 tokens, discarding longer sequences rather than truncating them. Training sustained 56 to 58 samples/s at 42.5\,GB peak memory per GPU. Each iteration below starts cleanly from base GLM-OCR and varies only the curated data mixture.

\paragraph{Iterative data refinement (v1 to v3).} Progressive data curation produced steady, measurable gains across development and public benchmarks (Table~\ref{tab:sft}).
\begin{itemize}
  \item \textbf{Teacher v1 (1.10M samples, 25\% handwriting)} delivered large immediate improvements over base GLM-OCR on the development sets, raising \expcdm{} by 9.65 points on synthetic typeset and 17.75 points on handwriting. Diagnostic inspection revealed that unnormalized repeated horizontal spacing commands in raw array labels induced 57 looping outputs on typeset items, 50 of them on UniMER CPE, motivating our spacing canonicalization rule in normalizer v0.5.
  \item \textbf{Teacher v2 (1.20M samples, normalizer v0.5)} retrained on 1,202,919 spacing-canonicalized samples in 6\,h\,07\,min, raised short formulas to 20\% of the typeset mix, and doubled HME100K's share of the handwriting mix to 34\%. Genuine loops on UniMER fell sharply from 56 down to 6 with zero spacing runs, and HME100K accuracy rose by 1.42 points over v1.
  \item \textbf{Teacher v3 (1.87M samples, real pages and sans-serif math)} expanded the corpus with real arXiv page crops contributing 20.0\% of typeset examples, synthetic PDF-text crops, and sans-serif slide mathematics, totaling 1,867,227 samples across 1,400,420 typeset and 466,807 handwritten items trained in 9.0\,h over 7,409 steps. As shown in Table~\ref{tab:sft}, v3 preserves strong synthetic typeset and handwritten accuracy while leaping by 20.61 points on real arXiv pages. Even after stripping adjacent inline punctuation from both predictions and references, v3 reaches 95.80\% against 83.94\% for base GLM-OCR, an 11.86-point structural lead. Sans-serif training also cut spurious \cmd{mathsf} predictions on held-out sans-serif fonts by more than half, from 202 instances in v2 down to 93 in v3, and lifted UniMER SCE accuracy by 1.22 points over v2.
\end{itemize}

\begin{table}[tbp]
\centering
\small
\begin{tabular}{@{}lrrr>{\columncolor{s2tband}}r@{}}
\toprule
\textbf{Evaluation set} & $n$ & \textbf{Base GLM-OCR} & \textbf{Teacher v2} & \textbf{Teacher v3} \\
\midrule
\texttt{dev\_typeset\_v1} (synthetic) & 1,998 & 73.23 & 83.42 & \textbf{84.11} \\
\texttt{dev\_hand\_proxy\_v1} & 1,962 & 54.31 & \textbf{71.81} & \textbf{71.81} \\
\texttt{dev\_typeset\_pdfcrop\_v2} (real pages) & 2,000 & 70.44 & 72.64 & \textbf{93.25} \\
\midrule
UniMER SPE (simple printed) & 6,762 & 75.52 & \textbf{84.09} & 83.32 \\
UniMER CPE (complex printed) & 5,921 & 49.99 & \textbf{74.28} & 72.97 \\
UniMER SCE (screen captures) & 4,742 & \textbf{87.58} & 83.99 & 85.21 \\
UniMER HWE (handwritten) & 6,332 & 67.48 & 74.65 & \textbf{75.30} \\
CROHME 2014 / 2016 & 981 / 1,147 & 71.56 / 71.58 & 84.40 / \textbf{84.22} & \textbf{85.83} / 83.00 \\
CROHME 2019 / 2023 & 1,199 / 2,300 & 71.14 / 73.04 & 84.49 / 82.00 & \textbf{84.57} / \textbf{82.35} \\
HME100K test & 24,607 & 62.83 & 68.08 & \textbf{68.63} \\
\bottomrule
\end{tabular}
\caption{Supervised fine-tuning progression from base GLM-OCR through Teacher v2 to the final Teacher v3 (\expcdm{} \%, evaluated in vLLM with SDK repetition penalty 1.1 under normalizer v0.5). Only the first three development sets guided model selection, while the public test splits are reported solely for evaluation. Bold marks the highest score in each row.}
\label{tab:sft}
\end{table}

\paragraph{Greedy decoding for the fine-tuned teacher.} While the default GLM-OCR software development kit (SDK) applies a repetition penalty of 1.1, evaluating Teacher v3 with deterministic greedy decoding improves accuracy by 1.12 points on handwriting and 0.65 points on real arXiv pages with only 3 runaways across 5,961 development items, all caught cleanly by the repetition guard. Our cascade therefore executes the quantized teacher with greedy decoding.

\subsection{Teacher Reinforcement Learning with a CDM Reward}
\label{sec:grpo}

Because supervised fine-tuning optimizes token-level cross-entropy rather than visual rendering fidelity, we systematically investigated whether Group Relative Policy Optimization (GRPO) \citep{grpo} with a direct visual CDM reward could improve the fine-tuned teacher further.

\paragraph{Experimental setup and prompt selection.} We ran the GRPO trainer in Transformer Reinforcement Learning (TRL) \citep{trl} with online rollouts generated by a vLLM \citep{vllm} server on one GPU, NCCL weight synchronization after every optimization step, and data-parallel policy updates across the remaining two GPUs. The reward assigns each syntactically valid prediction its CDM F1 score, adds a $+0.1$ bonus for an exact match ($\text{CDM}=1$), and applies a $-0.2$ penalty for runaway generation. Predictions matching the normalized reference verbatim bypass CDM rendering, scorer timeouts receive neutral zero advantage, and prompt groups with zero reward variance are masked out. Each update draws 8 rollouts at temperature 1.0 across 64 inputs using a learning rate of $2\times 10^{-6}$ without a KL penalty over one pass of 312 steps.

To focus policy updates on informative examples, we sampled 112,000 items from v3's training corpus and generated 8 rollouts per item. Selecting prompts with 1 to 7 exact matches out of 8 retained 16.9\% of typeset and 47.2\% of handwritten items. We compared three prompt curricula. Run~1 used the full mixed-outcome subset of 10,809 typeset and 9,191 handwritten items, Run~2 focused on prompts correct 1 to 6 times out of 8 across 5,810 typeset and 14,190 handwritten items, and Run~3 filtered strictly to mixed-outcome prompts whose greedy prediction was incorrect, covering 1,893 typeset and 4,778 handwritten items over roughly three passes across 312 steps.

\begin{figure}[tbp]
\centering
\includegraphics[width=\linewidth]{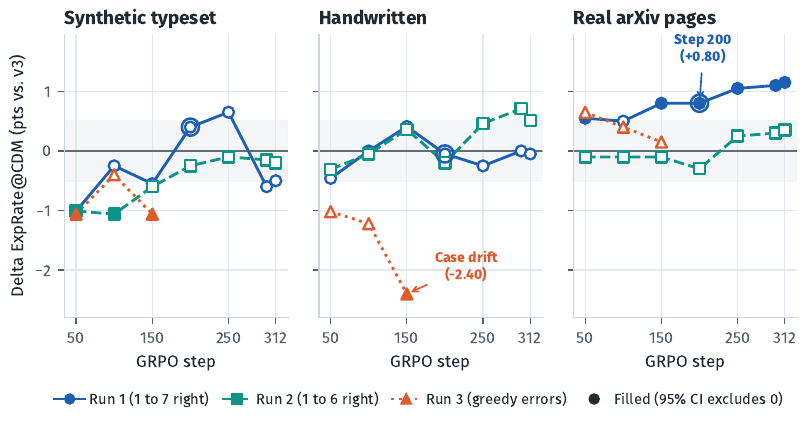}
\caption{GRPO optimization trajectories relative to supervised Teacher v3 ($\Delta$\expcdm{} in percentage points across training steps) on synthetic typeset, handwritten, and real arXiv page development sets. Filled markers denote 95\% bootstrap confidence intervals excluding zero, and circles around Run~1 step~200 mark the checkpoint selected by maximizing $\min(\text{typeset}, \text{handwritten})$. Run~3 was terminated early at step~173 after exhibiting strong case-drift bias on handwriting.}
\label{fig:grpo}
\end{figure}

\paragraph{Empirical dynamics of GRPO on greedy formula decoding.} Figure~\ref{fig:grpo} tracks all three GRPO runs across training checkpoints. Across Runs~1 and~2, greedy accuracy on synthetic typeset and handwriting oscillated within noise around the v3 baseline. Even the highest-ranked checkpoint under our selection rule (Run~1 step~200) remained statistically level on synthetic typeset and handwriting despite modest gains of 0.80 points on real pages and 0.52 points on HME100K test. Evaluated with plain greedy decoding on both sides, Run~1 step~200 trailed v3 slightly on both typeset and handwritten development sets.

Analyzing rollout statistics uncovers two general mechanisms explaining why supervised Teacher v3 outperforms GRPO for deterministic decoding. First, during Run~1 the fraction of exactly right temperature-1.0 rollouts rose substantially from 0.69 to 0.77 while token entropy dropped from 0.079 to 0.051 and zero-variance prompt groups climbed from 29\% to 56\%. GRPO concentrated probability mass by pruning low-probability erroneous tails that greedy decoding never selected in the first place, flipping greedy predictions on roughly 3\% of typeset and 8\% of handwritten items in near-equal positive and negative proportions. Second, restricting prompts solely to greedy mistakes (Run~3) systematically biased visually ambiguous glyphs toward their minority case. Because 20\% of Run~3's handwritten greedy errors differed from the ground truth exclusively in letter case, pushing the model away from its greedy prior caused lower-case letters such as $x$, $p$, and $\varphi$ to be predicted increasingly as upper-case $X$, $P$, and $\Phi$, raising case-only errors on lower-case labels from 29 at step~100 to 59 at step~150. Guided by these clean empirical findings, we adopt supervised Teacher v3 directly as our production teacher and train our student on the same curated corpus.

\subsection{Student Model Recipe and Architecture Ablations}
\label{sec:student}

\paragraph{Ground-truth supervision and compact LaTeX tokenizer.} The student trains directly on Teacher v3's ground-truth corpus, comprising 1,867,089 samples after filtering 138 sequences exceeding 1,024 student tokens, resized to roughly 80K pixels per image. Training directly on verified ground truth prevents propagating teacher biases while preserving complementary error patterns that amplify cascade gains. We construct a specialized 1,003-token vocabulary comprising LaTeX control words, control symbols, full environment delimiters including their names such as \cmd{begin\{array\}}, and single characters, omitting math-mode whitespace while retaining spaces inside text-mode arguments. Verified across all 1,859,173 training labels, tokenization and detokenization round-trip with zero failures and zero unknown tokens, and 3,000 of 3,000 sampled rewritten labels render pixel-identically in KaTeX.

\paragraph{Optimization protocol.} Each student trains for 10 epochs on a single GPU with BF16 autocast and AdamW using a peak learning rate of $5\times 10^{-4}$ for the 20.9M model, 2,000 warmup steps, cosine decay to 2\% of peak, weight decay of 0.05, label smoothing of 0.1, and a 0.5-weighted auxiliary cross-entropy loss on the two multi-token prediction heads. Batches are grouped by image resolution and target length to maximize GPU utilization. The 20.9M student completed 89,880 optimization steps in 235\,min at a median throughput of 1,346 samples/s. Checkpoints are selected strictly via an exact-canonical-match proxy on a fixed development subset before running full development evaluations.

\begin{table}[tbp]
\centering
\small
\begin{tabular}{@{}lrrrrl@{}}
\toprule
\textbf{Student configuration (20.9M)} & \textbf{Typeset} & \textbf{Handwritten} & \textbf{Pages} & \textbf{CPU p95 (s)} & \textbf{Outcome} \\
\midrule
v1 baseline (BatchNorm, $\approx$80K px) & 74.17 & 68.30 & 93.10 & 0.168 & Initial student \\
2 decoder and 6 encoder layers & 67.55 & 64.73 & 93.10 & 0.123 & Keeps 4 decoder layers \\
$\approx$160K px budget (BatchNorm) & 75.83 & 67.38 & 92.90 & 0.235 & Long $+$, short $-$ \\
Foreground crop (BatchNorm) & 71.01 & 65.80 & 92.70 & 0.184 & Mid-training checkpoint \\
Crop and adaptive budget (BatchNorm) & 74.87 & 70.13 & 92.90 & 0.257 & BatchNorm variance \\
GroupNorm & 77.24 & 70.03 & \textbf{94.70} & 0.254 & Stable across checkpoints \\
\rowcolor{s2tband}\textbf{GroupNorm and foreground crop} & \textbf{77.46} & \textbf{72.48} & 94.20 & 0.245 & \textbf{Selected recipe for scaling} \\
GroupNorm, crop, and adaptive budget & 77.02 & 72.12 & 93.50 & 0.322 & Extra latency, no gain \\
GroupNorm, crop, and 6 decoder layers & 78.22 & 72.88 & 93.50 & 0.371 & CI includes zero, slower \\
\bottomrule
\end{tabular}
\caption{Architecture and preprocessing ablation study on the 20.9M student evaluated on the development sets (PyTorch BF16 \expcdm{} \%, with plain INT8 CPU p95 latency on four pinned cores). Pairing GroupNorm with tight foreground cropping (shaded) eliminates checkpoint instability and lifts synthetic typeset accuracy by $+3.29$ points and handwriting accuracy by $+4.18$ points over v1.}
\label{tab:student}
\end{table}

\paragraph{GroupNorm eliminates checkpoint instability.} Table~\ref{tab:student} summarizes our nine-configuration ablation study. Under size-sorted batching, individual batches frequently skew heavily toward a single domain, with the per-batch handwriting fraction spanning a 10th percentile of 0, a median of 0.14, and a 90th percentile of 0.80. Consequently, BatchNorm \citep{batchnorm} running statistics drift with the final few batches prior to checkpoint saving. One BatchNorm model fluctuated from $67.38\%$ to $52.65\%$ on handwriting between adjacent checkpoints despite flat training loss, and recomputing BatchNorm statistics over 200 random batches still dropped v1 by 4.79 points on handwriting. Replacing BatchNorm with GroupNorm normalizes every image independently, completely eliminating cross-checkpoint variance so the final epoch remains within noise of the peak checkpoint. GroupNorm simultaneously lifted synthetic typeset accuracy from $74.17\%$ to $77.24\%$, real arXiv pages from $93.10\%$ to $94.70\%$, and formulas exceeding 150 tokens by $+14.94$ points relative to v1.

\paragraph{Foreground cropping, pixel budget, and decoder depth.} Pairing GroupNorm with tight foreground cropping focuses the 80K-pixel budget directly on ink strokes, adding 2.45 points on overall handwriting and 6.49 points on scanned CROHME pages at zero latency overhead (Table~\ref{tab:student}). Expanding to an adaptive 80K to 240K pixel budget yielded no improvement under GroupNorm while increasing p95 latency by 77\,ms. Deepening the 20.9M decoder from four to six layers produced small shifts well within sampling noise while raising p95 latency to 0.371\,s. Conversely, trimming the decoder to two layers degraded accuracy sharply across both domains. We therefore selected GroupNorm with foreground cropping and four decoder layers at width 384 as the foundation for our scaling study.

\paragraph{Student accuracy relative to the teacher.} Even at 20.9M parameters, 63 times smaller than the 1.3B teacher, our student matched greedy Teacher v3 on handwriting and edged ahead on real arXiv pages. Scaling to the shipped 104.4M student (Section~\ref{sec:scaling}) elevates performance even further. Evaluated end to end through its quantized deployment inference pipeline against the Q8\_0 teacher (Figure~\ref{fig:dev}), the 104.4M student surpasses the 1.3B teacher by 1.38 points on handwriting and 0.45 points on real arXiv pages while narrowing the synthetic typeset gap from 7.24 points at 20.9M down to 4.52 points.

\paragraph{INT8 quantization parity and deployment pipeline fidelity.} Every exported ONNX checkpoint passes a strict quantization gate requiring INT8 \expcdm{} to stay within 0.3 points of FP32 batch-size-1 inference across 500 development items. Using FP32 at batch size 1 as the true reference is essential because batched BF16 evaluation pads images inside each batch, which alters GroupNorm statistics on 14 to 25 of 500 items across three checkpoints. Against exact FP32 batch-size-1 execution, our INT8 export of the 20.9M student flips zero correctness outcomes in both plain and verified blockwise parallel decoding, matching 491 of 500 strings verbatim. On the full deployment inference pipeline with INT8 ONNX, blockwise parallel decoding, and the repetition guard, the 20.9M student achieves $77.36\%$ on synthetic typeset, $94.05\%$ on real pages, and $71.97\%$ on handwriting, and the shipped 104.4M INT8 export matches FP32 on 490 of 500 parity items while scoring $+0.20$ points higher (Section~\ref{sec:res-scaling}).

\subsection{Scaling Student Capacity and Long-Formula Data}
\label{sec:scaling}

Because the 20.9M student consumes just one tenth of our 1.5\,s CPU latency budget while formulas exceeding 150 tokens accounted for only 3.9\% of our initial typeset training shards, compared with roughly three quarters of UniMER CPE, we designed a controlled $3\times 2$ model scaling study spanning model capacity and long-formula representation with all architecture and selection criteria fixed prior to training.

Model capacity scales jointly across width, depth, and CNN channels across three configurations. The 20.9M model uses width 384, 3 encoder and 4 decoder layers, and 32 to 256 CNN channels. The 50.8M model uses width 512, 4 encoder and 6 decoder layers, and 48 to 384 channels. The 104.4M model uses width 640, 6 encoder and 8 decoder layers, and 64 to 512 channels. Each capacity trains both on Teacher v3's standard mix and on an enriched mix augmented with 93,979 additional typeset samples of 151 to 400 tokens, comprising 49,763 freshly rendered latex-formulas-80M formulas absent from earlier shards and 44,216 previously unused UniMER-1M printed crops. Every model is benchmarked end to end on its deployment inference pipeline across domain and length strata alongside emulated CPU p95 latency. Our pre-specified selection rule picks the largest model passing INT8 parity whose emulated CPU p95 stays within a conservative 0.75\,s selection margin, half the 1.5\,s budget to preserve ample headroom for slower laptops, and selects the more accurate data variant on the development sets.

\paragraph{Width-scaled learning rates accelerate cross-attention convergence.} Every GroupNorm encoder-decoder initially traverses a brief optimization plateau where the decoder models LaTeX token priors before cross-attention locks onto visual features. At a fixed $5\times 10^{-4}$ learning rate, deeper and wider decoders linger longer on this plateau, shifting exit from 3,000 to 5,500 steps for four-layer 20.9M models to roughly 10,000 steps for six-layer or long-formula 20.9M models, while 50.8M and 104.4M runs remained on the plateau past 10,000 and 6,750 steps respectively. Reducing the peak learning rate inversely with model width cleanly resolves this dynamic. At $2.5\times 10^{-4}$ the 50.8M model exited near step 7,500, and at $1.5\times 10^{-4}$ the 104.4M model exited near step 4,000, converging faster than every smaller variant and reading more development formulas by step 10,000 than the 20.9M student. We also tested an auxiliary bag-of-symbols encoder head inspired by joint CTC-attention \citep{jointctc} and symbol-counting networks \citep{can}, which left plateau duration unchanged at the tested loss weight, confirming that width-scaled learning rates offer the simplest and cleanest solution. Section~\ref{sec:res-scaling} presents the full scaling study, in which our pre-registered rule selects the 104.4M student trained with long-formula data over 95,440 steps in 24\,h, reaching its best development proxy at step 90,000.

\section{Evaluation Methodology}
\label{sec:eval}

Evaluating mathematical formula recognizers accurately requires strict methodological discipline. A visual metric can overlook subtle font or structural errors, an unguarded scorer process can time out silently and masquerade as an incorrect prediction, and dataset-specific label conventions can shift aggregate scores by several percentage points. This section establishes our measurement protocol, companion render-exact metric, and scorer reliability safeguards, while Section~\ref{sec:leakage} presents our comprehensive data-leakage audit.

\subsection{Metrics and Experimental Protocol}

\paragraph{CDM and \expcdm.} Character Detection Matching (CDM) \citep{cdm} renders both the predicted LaTeX and the ground-truth reference, spatially matches individual rendered glyphs by visual appearance and location, and computes an F1 score. Throughout this report, our headline accuracy metric is \expcdm{}, defined as the percentage of formulas achieving a perfect CDM score of 1.0, representing expressions a user can paste directly without manual edits. We execute the official unmodified CDM implementation from the UniMERNet repository at a pinned commit. Under this harness, we reproduce published GLM-OCR scores \citep{mineru25pro} within 0.2 points of mean CDM, obtaining 97.66 against 97.77 on screen captures and 94.99 against 95.10 on handwriting. Runaway generations and errored outputs are counted strictly as failures, while reference labels that fail to compile in CDM itself are excluded identically to the official evaluation script (2 of 23,757 items on UniMER-Test).

\paragraph{Evaluation protocol and statistical uncertainty.} All architecture, data, and calibration choices are made exclusively on our development sets. Public benchmark test splits and our frozen synthetic test set serve strictly for final reporting and never inform model selection. Pairwise system differences are evaluated via paired bootstrap resampling (10,000 resamples), with full 95\% confidence intervals reported for our primary benchmark comparisons in Tables~\ref{tab:crit2} and~\ref{tab:app-public}. Because each configuration is trained once, these intervals capture evaluation-set sampling uncertainty. Results are stratified by input domain, benchmark subset, and ground-truth token length ($\le 20$, 21 to 60, 61 to 150, and $>150$ metric tokens). A \emph{runaway generation} is defined consistently as any output reaching the maximum token limit or halted by the repetition guard.

\paragraph{Standardized baseline execution.} Every compared system executes inside the same evaluation harness using its own documented inference configuration, evaluated across identical benchmark splits, normalizer version, and CDM scorer. TexTeller~3.0, TexTeller\_en, and Pix2Text MFR~1.5 run from revision-pinned checkpoints. GLM-OCR, PaddleOCR-VL-1.6, and PaddleOCR-VL-1.8 run in vLLM \citep{vllm} using each model's official formula recognition prompt.

\paragraph{End-to-end latency measurement.} Wall-clock timing starts from raw encoded image bytes in memory and stops only after the final validated LaTeX string is produced. Image decoding, foreground cropping, resizing, neural inference, the repetition guard, and in-process KaTeX validation and repair all fall inside the timed window. Following 20 warm-up invocations, our stratified latency benchmark covers up to 60 formulas per length bucket across development sets, totaling 361 items, and executes three full passes. Under the emulated CPU-only profile, all process threads run pinned to four workstation cores for controlled cross-system comparison, complemented by direct end-to-end measurements on a consumer laptop.

\subsection{Diagnostic Audit of CDM Blind Spots}

Because CDM evaluates visual glyph overlap rather than exact typographic equivalence, it can occasionally assign a perfect score of 1.0 to outputs that still contain minor visual or structural discrepancies \citep{cdmfp}. Inspecting 50 randomly sampled $\text{CDM}=1$ outputs per benchmark across models uncovered three concrete diagnostic patterns.
\begin{itemize}
  \item \textbf{Font-style substitutions.} On synthetic typeset expressions rendered with held-out sans-serif and upright fonts (Fira Math and Euler), plain letters closely resemble explicit style macros such as \cmd{mathsf}, \cmd{mathrm}, \cmd{mathtt}, or \cmd{mathfrak}, and CDM routinely treats these style swaps as exact matches. Across 50 sampled $\text{CDM}=1$ items on \texttt{dev\_typeset\_v1}, 30 of the 20.9M student's outputs and 35 of Teacher v3's outputs were strictly pixel-identical, with nearly all remaining differences attributable to font-style macros. This characteristic of CDM affects compared recognizers symmetrically. On UniMER CPE, roughly 10 of 50 $\text{CDM}=1$ outputs carry a style swap for TexTeller\_en (whose default post-processing strips style commands), compared with roughly 7 of 50 for our shipped 104.4M student.
  \item \textbf{Subscript and superscript scope.} On CROHME, CDM awards a score of 1.0 despite differing subscript or superscript scope on 2.35\% of base GLM-OCR predictions and 1.39\% of PaddleOCR-VL-1.6 predictions, with initial manual inspection confirming roughly 5 of 50 base GLM-OCR items exhibiting lost bold weight, shifted script scope, or altered overline span.
  \item \textbf{High pixel fidelity on real pages and handwriting.} On authentic document and handwritten distributions, \expcdm{} aligns closely with pixel-level exactness. Among 50 sampled $\text{CDM}=1$ predictions, our 20.9M student achieved 48 render-exact matches on real arXiv PDF crops and 49 on handwriting, while the shipped 104.4M student achieved 43 on real pages, 48 on handwriting, and 30 on held-out synthetic fonts.
\end{itemize}

\subsection{Render-Exact Match Companion Metric}

To guide internal model selection with maximum sensitivity to font styles and script structure, we developed a strict pixel-level companion metric called \emph{render-exact match}. Both prediction and reference are stripped of spacing commands and rendered through the exact same KaTeX engine, counting as a match only when the resulting bitmaps are pixel-identical. Validated on \texttt{dev\_typeset\_v1}, render-exact match achieves 100\% recall across all 6,785 mathematically equivalent LaTeX rewrites we synthesized, covering varied braces, \cmd{frac12} versus \cmd{frac\{1\}\{2\}}, \cmd{le} versus \cmd{leq}, inserted thin spaces, and identity transforms, and 100\% rejection across all 6,916 single-token perturbations, including swapping one Latin or Greek symbol, deleting a superscript, adding an overbar, or exchanging \texttt{\^{}} and \texttt{\_}. Because render-exact match enforces strict layout uniformity such as identical array spacing and delimiter sizing, it is designed specifically for comparing our own checkpoints sharing one canonical convention, while \expcdm{} serves as the convention-invariant metric for fair cross-system benchmarking.

\subsection{Scorer Reliability and Inference Determinism}

\paragraph{Eliminating silent scorer timeouts.} The official CDM script abandons compilation after 30\,s by terminating only its parent shell, leaving runaway \texttt{pdflatex} child processes saturating CPU cores in the background. During early baseline runs, accumulated orphan processes overloaded the host and caused 6\% to 8\% of valid rendered pairs to score zero instead of the normal 0\% to 1\%. Our hardened evaluation harness executes \texttt{pdflatex} inside process-group hard timeouts, retries suspicious zero scores, tracks unscorable items separately from genuine errors, and raises an automatic alert if suspicious zeros exceed 2\%. Re-scoring all baseline predictions under this hardened harness shifted no benchmark by more than 0.01 points and reproduced all 1,998 F1 scores identically across repeated runs.

\paragraph{Deterministic single-slot inference.} Parallel batching inside serving engines can introduce floating-point non-determinism. Running llama.cpp with 8 concurrent slots caused minor run-to-run variation, yielding 392 of 400 identical outputs across passes, whereas single-slot execution reproduced 400 of 400 outputs verbatim against the official reference conversion. Both our quantized teacher evaluation and our student parity verification therefore operate strictly at batch size 1.

\subsection{Quantifying Label Conventions}

Applying normalizer v0.5 uniformly across all models ensures a level playing field, shifting base GLM-OCR scores by at most 0.34 points relative to v0.4. Four benchmark-specific conventions are important when interpreting cross-system results.
\begin{itemize}
  \item \textbf{UniMER-Test screen captures (SCE).} SCE targets were generated via Mathpix and retain tool-specific traits, such as hyphens in place of typographic dashes and trailing prose punctuation, while its grayscale images are padded or resized to multiples of 32\,px. Harmonizing dash and trailing-punctuation conventions on both sides lifts base GLM-OCR and early teacher runs by 3 to 4 points and accounts for 0.80 points of the initial difference between them. We retain SCE strictly for evaluation under unmodified CDM.
  \item \textbf{Real arXiv page crops.} Inline formulas extracted from full pages frequently border commas or periods omitted from our pure-math targets. Stripping trailing sentence punctuation symmetrically moves base GLM-OCR from 70.44\% to 83.94\% on \texttt{dev\_typeset\_pdfcrop\_v2} while Teacher v3 rises from 93.25\% to 95.80\%.
  \item \textbf{String-match ExpRate on handwriting sets.} Because screen2tex outputs unified canonical LaTeX rather than dataset-specific macro dialects, raw string-match ExpRate reflects formatting convention differences alongside visual recognition. For example, Teacher v3 scores 53.01\% on CROHME 2014 exact string match versus 86.14\% \expcdm{}. Appendix~\ref{app:tables} reports conventional exact, $\le 1$ error, and $\le 2$ error rates for completeness.
  \item \textbf{UniMER printed subsets.} PaddleOCR-VL-1.6 outperforms base GLM-OCR by roughly 19 points on SPE and 41 points on CPE while trailing on CROHME, and emits UniMER's distinctive spaced LaTeX formatting in 0.5\% of predictions, consistent with in-distribution printed training.
\end{itemize}

\section{Data Leakage Audit}
\label{sec:leakage}

Public mathematical expression benchmarks frequently repackage older datasets and reuse canonical formulas across splits. Training contamination can therefore distort evaluation in two opposite directions, either inflating our own scores through unintended overlap or inflating baseline scores when third-party recognizers trained on public test sets. We perform a rigorous audit in both directions.

\subsection{Decontamination of Our Training Corpus}
\label{sec:leak-ours}

Before packaging any training shard, every candidate source was screened against all development sets, our frozen synthetic test set, every public test split, and the 10,000-formula reserved pool. Screening combined file identifiers, exact ink trajectory hashes, decoded pixel equality, perceptual hashes paired with labels, near-duplicate image matching, and normalized LaTeX string matching both with and without braces. This proactive screen uncovered substantial embedded test contamination inside widely used public training distributions.

\begin{itemize}
  \item \textbf{CROHME 2014 test split inside a training directory.} The official CROHME 2023 bundle places the entire 2014 test set inside \texttt{train/CROHME2019}. Excluding this directory up front ensured zero training inks or images match any CROHME test item.
  \item \textbf{Test formulas inside CROHME 2023 training and artificial inks.} Exactly 249 of CROHME 2023's 1,045 training items reuse CROHME 2019 test formulas, 15 training items share both formula and writer with a 2023 test item, and its artificial ink generator drew from a pool containing 1,692 CROHME 2023 test formulas.
  \item \textbf{Unseparated test splits inside latex-formulas-80M handwriting.} The online-ink portion of latex-formulas-80M bundles MathWriting and CROHME together with their validation and test splits without split metadata. We omitted its entire handwritten subset and sourced handwriting exclusively from the official upstream repositories.
  \item \textbf{Duplicate photos inside HME100K's official split.} Exactly 119 HME100K training photographs are pixel-identical to test photographs. We removed all 130 training images exhibiting any pixel or near-duplicate match against HME100K test or UniMER-Test HWE. The same pixel matching established that UniMER-Test HWE (6,332 items) consists of 3,000 HME100K test photos combined with CROHME test images.
  \item \textbf{Embedded handwriting and formula overlaps in UniMER-1M.} Among UniMER-1M's 986,122 images, 11,277 are CROHME-style handwritten bitmaps that we excluded to avoid duplicating CROHME, one printed image matched a UniMER-Test item pixel for pixel, and 121,657 printed items sharing a normalized formula with any evaluation set were removed under our typeset rule.
\end{itemize}

\paragraph{Domain-specific decontamination protocol.} For all typeset data, we enforce strict formula-level and near-duplicate image disjointness, discarding any training sample whose normalized LaTeX appears in the reserved pool or in any evaluation set. For handwritten data, we apply the field's standard writer-disjoint protocol, since distinct human writers routinely write common textbook expressions. A handwritten training sample is removed whenever its formula appears in the reserved pool, development sets, or frozen test set, whenever its image or ink duplicates or near-duplicates a test item, whenever the same writer produced that expression in a test split, or whenever it was synthesized from a test label. Authentic human samples written by distinct writers whose expressions appear only in public test splits are retained for strict comparability with published baselines. Under this standard protocol, 12,935 genuine human training examples remain eligible, comprising 8,382 from HME100K, 3,885 from MathWriting, and 668 from CROHME, including standard cross-writer label overlap across 7,766 exact-label HME100K images where upstream writer IDs are absent.

\paragraph{Post-build shard verification.} Every finalized shard written to disk underwent a second independent verification sweep against all registered evaluation splits and the reserved pool. In the initial build, 971 labels overlapping HME100K test, registered immediately afterward with zero image matches, were filtered cleanly at training time, and the 281,173 real arXiv page crops produced zero matches. Across all synthetic and real-page development sets, papers and canonical formulas remain strictly disjoint from training.

\subsection{Auditing Open Local Baselines for Test Contamination}
\label{sec:leak-baselines}

TexTeller's public documentation notes that latex-formulas-80M trained TexTeller~3.0 and that its handwritten subsets aggregated existing open handwriting corpora including their test splits \citep{texteller}. Consistent with that documentation, TexTeller~3.0 scores between 97.30\% and 100.00\% on every CROHME year and 98.22\% on HME100K (Table~\ref{tab:public}), far above every multimodal LLM and specialist model evaluated. To establish fair, uncontaminated comparisons, we designed four progressively stronger diagnostic checks distinguishing true generalization from test-set memorization.

\paragraph{Check 1. Hard-item accuracy relative to leave-one-out references.} A model generalizing without test exposure rarely solves the hardest items missed simultaneously by every other strong recognizer. Fixed prior to inspecting baseline scores, this check defines the \emph{hard items} of each split as those missed by all four reference systems, namely our student, our teacher, GLM-OCR, and PaddleOCR-VL-1.6. To calibrate normal variation, we compute a leave-one-out reference range by scoring each reference system on the items missed by the other three. Table~\ref{tab:leak-baselines} reports the stark separation. Across CROHME 2014 to 2023, HME100K, and UniMER HWE, leave-one-out references solve between 6.1\% and 35.6\% of items missed by their peers, whereas TexTeller~3.0 solves 91.51\% to 100.00\% of hard items, TexTeller\_en solves 64.56\% to 91.04\%, and Pix2Text MFR~1.5 solves 43.28\% on HME100K, exceeding 2.5 times the reference upper bound. Because our own student and teacher trained on the identical official CROHME and HME100K training splits, shared training domain cannot account for this chasm.

\begin{table}[htbp]
\centering
\small
\begin{tabular}{@{}lrrrrl@{}}
\toprule
\textbf{Split} & \textbf{Hard items} & \textbf{TexTeller 3.0} & \textbf{TexTeller\_en} & \textbf{Pix2Text} & \textbf{Reference range} \\
\midrule
UniMER SPE & 181 & 8.84 & 12.71 & 16.57 & 6.2 to 8.6 (PVL-1.6 53.5) \\
UniMER CPE & 323 & 9.49 & 23.53 & 4.02 & 4.7 to 18.4 (PVL-1.6 71.7) \\
UniMER SCE & 320 & 8.15 & 13.12 & 6.56 & 7.8 to 20.4 \\
UniMER HWE & 745 & \cellcolor{s2talertbg}\textcolor{s2talert}{\textbf{92.48}} & \cellcolor{s2talertbg}\textcolor{s2talert}{\textbf{64.56}} & 30.60 & 9.6 to 18.5 \\
CROHME 2014 & 64 & \cellcolor{s2talertbg}\textcolor{s2talert}{\textbf{96.88}} & \cellcolor{s2talertbg}\textcolor{s2talert}{\textbf{89.06}} & 3.12 & 7.3 to 31.9 \\
CROHME 2016 & 92 & \cellcolor{s2talertbg}\textcolor{s2talert}{\textbf{100.00}} & \cellcolor{s2talertbg}\textcolor{s2talert}{\textbf{89.13}} & 4.40 & 6.1 to 28.7 \\
CROHME 2019 & 67 & \cellcolor{s2talertbg}\textcolor{s2talert}{\textbf{100.00}} & \cellcolor{s2talertbg}\textcolor{s2talert}{\textbf{91.04}} & 1.52 & 10.7 to 35.6 \\
CROHME 2023 & 205 & \cellcolor{s2talertbg}\textcolor{s2talert}{\textbf{96.59}} & \cellcolor{s2talertbg}\textcolor{s2talert}{\textbf{77.07}} & 4.41 & 10.5 to 24.1 \\
HME100K test & 4,392 & \cellcolor{s2talertbg}\textcolor{s2talert}{\textbf{91.51}} & \cellcolor{s2talertbg}\textcolor{s2talert}{\textbf{65.46}} & \cellcolor{s2talertbg}\textcolor{s2talert}{\textbf{43.28}} & 7.1 to 15.3 \\
MathWriting test & 1,434 & 30.89 & 25.45 & 2.16 & 7.4 to 19.5 \\
\bottomrule
\end{tabular}
\caption{Check~1 of the baseline leakage audit, reporting \expcdm{} (\%) on hard items missed by all four reference models alongside the leave-one-out reference range. Highlighted bold entries exceed 2.5 times the reference upper bound, cleanly separating leaked splits from clean splits where every baseline stays within 1.7 times the reference maximum.}
\label{tab:leak-baselines}
\end{table}

\paragraph{Check 2. Stratification by formula presence in released training data.} Next, we matched normalized test labels against the 1,175,590 samples in the two handwritten partitions of latex-formulas-80M and partitioned each benchmark into formulas present in the release versus formulas absent from it. As reported in Tables~\ref{tab:leak-split} and~\ref{tab:leak-summary}, virtually every public handwriting formula appears in the release, spanning 58.2\% on CROHME 2016 up to 100\% on HME100K and MathWriting. CROHME 2014 exhibits the sharpest direct drop. TexTeller~3.0 solves 99.17\% of formulas present in the release yet plunges by 53.02 percentage points to 46.15\% on the 13 absent formulas, whereas our uncontaminated teacher solves 12 of those same 13 formulas. Relative to our teacher control, TexTeller~3.0 exhibits a 59.4-point interaction jump specifically on formulas present in its training corpus. On CROHME 2016, 2019, 2023, and UniMER HWE, TexTeller~3.0 still scores 94.85\% to 100.00\% on unmatched labels, even where those subsets are 11.7 to 18.9 points harder for our teacher, reflecting minor label-reformatting differences between the release and upstream InkML that Checks~1, 3, and 4 resolve directly.

\begin{table}[htbp]
\centering
\small
\begin{tabular}{@{}lrcc>{\columncolor{s2tband}}c@{}}
\toprule
\textbf{Benchmark} & \makecell[r]{\textbf{Items (formula in /}\\\textbf{not in release)}} & \textbf{TexTeller 3.0} & \textbf{TexTeller\_en} & \textbf{screen2tex Teacher} \\
\midrule
UniMER HWE & 5,999 / 331 & 98.48 / 96.98 & 93.07 / 89.73 & 77.88 / 79.15 \\
CROHME 2014 & 960 / 13 & 99.17 / \textcolor{s2talert}{\textbf{46.15}} & 97.60 / 76.92 & 85.94 / 92.31 \\
CROHME 2016 & 664 / 477 & 100.00 / 99.79 & 98.64 / 98.32 & 88.40 / 76.73 \\
CROHME 2019 & 1,117 / 74 & 100.00 / 100.00 & 98.57 / 97.30 & 86.48 / 67.57 \\
CROHME 2023 & 2,128 / 136 & 97.46 / 94.85 & 95.82 / 88.97 & 83.51 / 71.32 \\
HME100K test & 24,607 / 0 & 98.22 / n/a & 91.66 / n/a & 72.14 / n/a \\
MathWriting test & 7,639 / 0 & 69.75 / n/a & 67.19 / n/a & 68.90 / n/a \\
\bottomrule
\end{tabular}
\caption{Check~2 of the baseline leakage audit, reporting \expcdm{} (\%) on test items whose normalized formula appears in the handwritten subsets of latex-formulas-80M versus unseen formulas (excluding items whose labels could not be keyed). Our uncontaminated teacher serves as the control, spotlighting TexTeller~3.0's 53.02-point drop on unseen CROHME 2014 formulas.}
\label{tab:leak-split}
\end{table}

\paragraph{Check 3. Direct pixel and perceptual-hash image matching.} To verify direct image inclusion, we drew a seeded random sample of shards from the released handwritten archives and compared decoded pixels and perceptual hashes against every benchmark test image. Across three sampled shards totaling 2,554 images from \texttt{handwritten\_nature}, exactly 247 images, or 9.7\% of the sample, matched HME100K test photographs pixel for pixel, and 39 matched UniMER HWE items, directly confirming that the released training archive embeds HME100K test imagery. Eight additional sampled images matched CROHME 2014 test renders in re-encoded form. In \texttt{handwritten\_online}, every stroke sequence is stretched onto a fixed $1162\times 770$ canvas, preventing exact pixel equality across a two-shard sample of 16,699 images, so formula overlap and Check~4 provide the decisive evidence.

\paragraph{Check 4. Memorization invariance under fresh ink re-rendering.} MathWriting presents a revealing contrast. Although latex-formulas-80M's online subset contains 11,452 samples carrying MathWriting test labels, far exceeding the 2,460 instances in MathWriting's training split, TexTeller exhibits no accuracy surge on MathWriting test (Tables~\ref{tab:leak-baselines} and~\ref{tab:leak-split}). Two hypotheses explain this pattern. First, TexTeller~3.0 shipped in June 2024, five months before the latex-formulas-80M release that bundled MathWriting test inks. Second, our MathWriting evaluation uses our own ink renderer rather than official raster bitmaps, raising the question of whether TexTeller memorizes pixel bitmaps or underlying stroke shapes.

\begin{figure}[tbp]
\centering
\includegraphics[width=\linewidth]{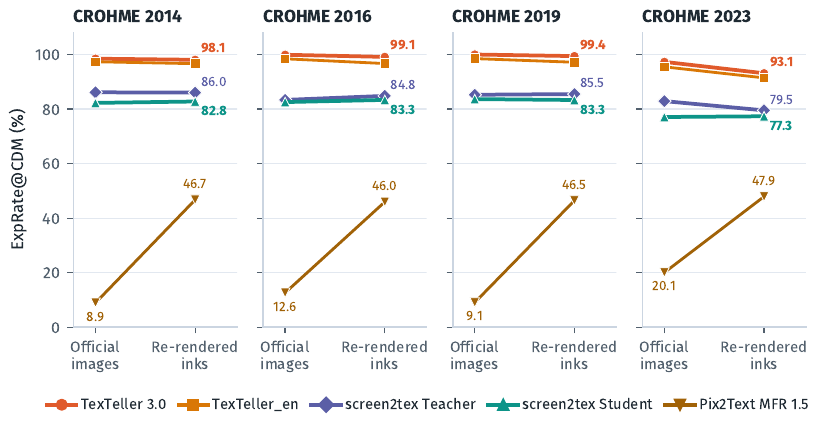}
\caption{Check~4 of the baseline leakage audit (ink re-rendering test), comparing \expcdm{} (\%) on official CROHME test images against our fresh renders of the exact same test inks styled identically to MathWriting. Both TexTeller models preserve 91\% to 99\% accuracy despite unseen rendering parameters, confirming stroke-level memorization of CROHME, while screen2tex student and teacher remain invariant across both formats.}
\label{fig:rerender}
\end{figure}

To distinguish these hypotheses decisively, we re-rendered all CROHME 2014 to 2023 test inks through the exact same rasterizer used for MathWriting and re-evaluated five models. Figure~\ref{fig:rerender} displays the slopegraphs across all four CROHME editions. Under fresh rendering, TexTeller~3.0 retains virtually its entire lead, scoring 96.55\% overall against our teacher's 83.01\%, a 13.54-point margin versus 14.55 points on official images. It still solves 85.1\% of items missed by both our student and teacher, where each of our models solves 33\% to 40\% of items the other misses. TexTeller\_en mirrors this behavior at 94.63\% on re-rendered CROHME inks versus 67.19\% on identically rendered MathWriting. Because TexTeller's CROHME memorization fully survives re-rendering while identically rendered MathWriting provides zero advantage, TexTeller~3.0 and TexTeller\_en demonstrably did not train on MathWriting test inks. Figure~\ref{fig:rerender} simultaneously confirms that our student and teacher stay within roughly 1 point across official and re-rendered inks and explains Pix2Text MFR~1.5's low scores on official 1-pixel $1010\times 1010$ CROHME canvases, which rise to 47.00\% on our fuller-stroke renders.

\begin{table}[htbp]
\centering
\small
\begin{tabular}{@{}lrrcc@{}}
\toprule
\textbf{Benchmark} & \makecell[r]{\textbf{Test formulas in}\\\textbf{TexTeller data}} & \makecell[r]{\textbf{Test images in}\\\textbf{sampled shards}} & \textbf{TexTeller} & \textbf{Pix2Text} \\
\midrule
UniMER HWE & 94.8\% & 39 of 2,554 & \cellcolor{s2talertbg}\textcolor{s2talert}{leaked} & \cellcolor{s2talertbg}\textcolor{s2talert}{leaked$^a$} \\
CROHME 2014 & 98.7\% & 8 of 2,554 (re-encoded) & \cellcolor{s2talertbg}\textcolor{s2talert}{leaked} & \cellcolor{s2tcleanbg}\textbf{clean} \\
CROHME 2016 & 58.2\% & 0 & \cellcolor{s2talertbg}\textcolor{s2talert}{leaked} & \cellcolor{s2tcleanbg}\textbf{clean} \\
CROHME 2019 & 93.8\% & 0 & \cellcolor{s2talertbg}\textcolor{s2talert}{leaked} & \cellcolor{s2tcleanbg}\textbf{clean} \\
CROHME 2023 & 94.0\% & 0 & \cellcolor{s2talertbg}\textcolor{s2talert}{leaked} & \cellcolor{s2tcleanbg}\textbf{clean} \\
HME100K test & 100.0\% & 247 of 2,554 & \cellcolor{s2talertbg}\textcolor{s2talert}{leaked} & \cellcolor{s2talertbg}\textcolor{s2talert}{leaked} \\
MathWriting test & 100.0\% & 0$^b$ & \cellcolor{s2tcleanbg}\textbf{clean} & \cellcolor{s2tcleanbg}\textbf{clean} \\
UniMER SPE, CPE, SCE & n/a & n/a & \cellcolor{s2tcleanbg}\textbf{clean} & \cellcolor{s2tcleanbg}\textbf{clean} \\
\bottomrule
\end{tabular}
\caption{Consolidated benchmark leakage verdicts derived from Checks~1 through~4. A split is classified as leaked when a baseline solves over 2.5 times the leave-one-out reference upper bound on hard items (Table~\ref{tab:leak-baselines}). $^a$UniMER HWE incorporates 3,000 HME100K test photos. $^b$The released online partition stretches inks onto a distinct canvas, and Check~4 verifies that TexTeller trained without MathWriting test inks.}
\label{tab:leak-summary}
\end{table}

\paragraph{Application of leakage verdicts.} Table~\ref{tab:leak-summary} summarizes our per-benchmark audit verdicts. For full transparency, Section~\ref{sec:res-public} reports every model on every public split while annotating leaked entries clearly. All head-to-head comparative evaluations against open local recognizers are computed strictly on uncontaminated pools, namely UniMER typeset splits plus MathWriting for TexTeller, and UniMER typeset splits, CROHME, and MathWriting for Pix2Text MFR~1.5. Check~1 also reveals strong in-distribution specialization among multimodal LLMs, as PaddleOCR-VL-1.6 resolves 53.5\% and 71.7\% of hard UniMER SPE and CPE items missed by the remaining references.

\section{Results}
\label{sec:results}

Unless stated otherwise, \emph{student} denotes our shipped 104.4M-parameter checkpoint running end to end through its deployment inference pipeline, combining INT8 ONNX weights, verified blockwise parallel decoding, a repetition guard, and deterministic KaTeX syntax repair, and \emph{cascade} denotes the GPU-assisted cascade profile pairing that student with our Q8\_0 GGUF Teacher v3.

\subsection{Capacity and Data Scaling}
\label{sec:res-scaling}

\begin{figure}[tbp]
\centering
\includegraphics[width=\linewidth]{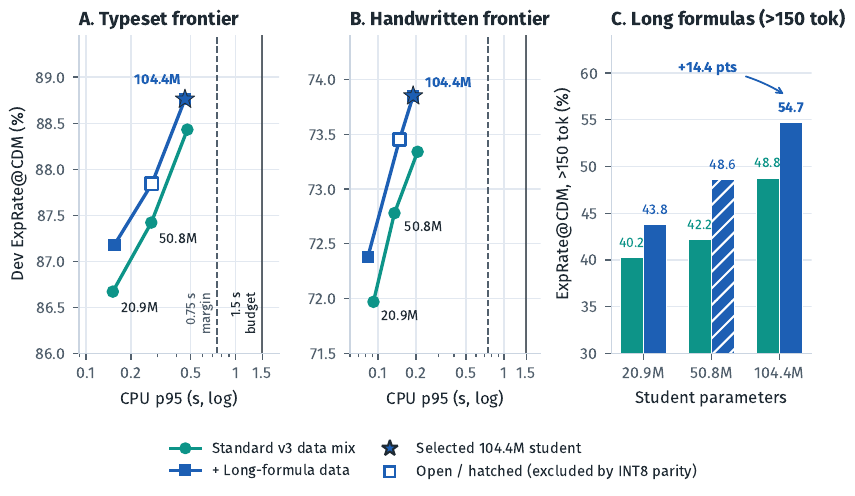}
\caption{Capacity and long-formula data scaling study for the six student models on their deployment inference pipeline. Panels~A and~B map pooled development \expcdm{} (\%, 5,988 typeset items and 1,962 handwritten items) against emulated CPU p95 latency on a logarithmic scale relative to the 0.75\,s selection margin and 1.5\,s budget. Panel~C isolates roughly 320 complex typeset expressions exceeding 150 tokens, showing a $+14.4$-point gain from 40.25\% at 20.9M to 54.69\% for the selected 104.4M long-formula student. The open/hatched 50.8M long-formula variant was filtered automatically by our strict INT8 quantization parity gate.}
\label{fig:scaling}
\end{figure}

Figure~\ref{fig:scaling} presents all six models from our capacity and long-formula scaling study (Section~\ref{sec:scaling}), evaluated end to end on their deployment inference pipeline across the pooled development sets and timed on four pinned CPU cores. Every model in the grid sits comfortably within our conservative 0.75\,s selection margin across both domains.

Typeset accuracy advances steadily at every capacity step, increasing by 0.77 points from 20.9M to 50.8M and by an additional 1.00 point from 50.8M to 104.4M, while emulated CPU p95 latency remains compact at 0.15\,s, 0.27\,s, and 0.46 to 0.48\,s respectively. Enriching the training corpus with long formulas delivers targeted improvements directly where complexity is highest (Figure~\ref{fig:scaling}C), lifting 104.4M accuracy on formulas above 150 tokens from 48.75\% to 54.69\% overall and by 8.11 points on UniMER-1M development formulas exceeding 150 tokens. Our automated INT8 parity check acts as a rigorous quality gate, excluding the 50.8M long-formula export because it differed by 0.40 points on 2 of 500 parity items against the 0.30-point limit while confirming that the 104.4M long-formula export matches FP32 verbatim on 490 of 500 items and scores 0.20 points higher.

Selected automatically by our pre-registered rule, the 104.4M long-formula student achieves 88.76\% pooled typeset and 73.85\% handwritten \expcdm{}, surpassing the earlier 20.9M model by 2.12 points on typeset and 1.89 points on handwriting. Pixel-level render-exact match improves in lockstep by 2.22 and 1.78 points, verifying that these gains reflect genuine visual precision rather than metric artifacts.

\subsection{Development Set Performance and Cascade Routing}
\label{sec:res-dev}

\begin{figure}[tbp]
\centering
\includegraphics[width=\linewidth]{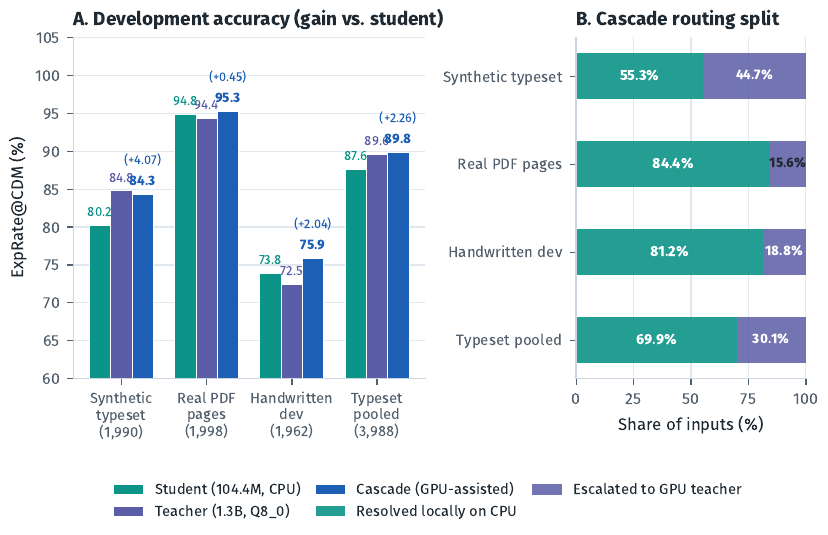}
\caption{Development set performance and routing efficiency. Panel~A compares \expcdm{} (\%) for the 104.4M CPU student, 1.3B Q8\_0 teacher, and GPU-assisted cascade across synthetic typeset (\texttt{dev\_typeset\_v1}), real arXiv pages (\texttt{dev\_typeset\_pdfcrop\_v2}), handwritten (\texttt{dev\_hand\_proxy\_v1}), and pooled typeset sets, annotating the cascade's gain over the student. Panel~B shows the cascade routing split, confirming that 70\% to 84\% of real-world queries complete locally on CPU while outperforming both individual models on real pages and handwriting.}
\label{fig:dev}
\end{figure}

Figure~\ref{fig:dev} compares our shipped 104.4M student, Q8\_0 teacher, and GPU-assisted cascade on the development sets alongside the fraction of queries resolved locally on CPU. Two strengths stand out immediately. First, the cascade outperforms \emph{both} constituent models simultaneously on real arXiv PDF pages and handwriting while reaching 89.82\% on pooled typeset formulas. Under 5-fold cross-fitted out-of-fold thresholds, cascade accuracy holds steady at 89.82\% typeset and 75.99\% handwritten, confirming strong generalization of the confidence estimator. Second, calibrated routing handles the vast majority of real-world inputs completely on CPU (Figure~\ref{fig:dev}B), resolving 84.4\% of real PDF pages, 81.2\% of handwritten items, and 69.9\% of pooled typeset inputs without ever waking the GPU teacher.

Compared with a cascade paired with the smaller 20.9M student, the 104.4M cascade cuts GPU escalation from 44.2\% down to 30.1\% on typeset formulas and from 28.4\% down to 18.8\% on handwriting while raising out-of-fold accuracy from 89.44\% to 89.82\% on typeset and from 74.41\% to 75.99\% on handwriting. Stratified by expression length (Appendix~\ref{app:tables}), the 104.4M student reaches 95.45\% on short typeset expressions up to 20 tokens, lifts complex expressions exceeding 150 tokens by $+9.44$ points over the 20.9M variant from 37.50\% to 46.94\% across 100 development items, and reaches 76.40\% up to 20 tokens and 62.90\% at 21 to 60 tokens on handwriting. For context against unmodified open multimodal LLMs on these exact sets, the strongest base backbone, PaddleOCR-VL-1.8, reached 80.46\% on synthetic typeset and 57.95\% on handwriting, and base GLM-OCR scored 70.44\% on real arXiv pages.

\subsection{Public Benchmarks Against Open Models}
\label{sec:res-public}

Table~\ref{tab:public} reports \expcdm{} across all ten public test splits for all nine evaluated systems inside our unified harness, with complete paired bootstrap intervals for our three tiers archived in Appendix~\ref{app:tables}. Table~\ref{tab:crit2} presents the pooled clean-benchmark comparison and paired bootstrap 95\% confidence intervals against the three open local recognizers, evaluating each local baseline strictly on the splits verified free of contamination in Section~\ref{sec:leak-baselines}, namely UniMER typeset and MathWriting for TexTeller, and UniMER typeset, CROHME, and MathWriting for Pix2Text MFR~1.5.

\begin{table}[tbp]
\centering
\footnotesize
\setlength{\tabcolsep}{3.3pt}
\begin{tabular}{@{}lrrrrrrr>{\columncolor{s2tband}}r>{\columncolor{s2tband}}r>{\columncolor{s2tband}}r@{}}
\toprule
 & & \multicolumn{3}{c}{\textbf{Open multimodal LLMs}} & \multicolumn{3}{c}{\textbf{Open local tools}} & \multicolumn{3}{c}{\textbf{screen2tex (ours)}} \\
\cmidrule(lr){3-5}\cmidrule(lr){6-8}\cmidrule(l){9-11}
\textbf{Benchmark} & $n$ & GLM & PVL-1.6 & PVL-1.8 & TT-3.0 & TT-en & P2T & Student & Teacher & Cascade \\
\midrule
UniMER SPE & 6,762 & 75.52 & \textbf{94.76} & 94.75 & 81.99 & 89.81 & 94.45 & 91.82 & 85.46 & 88.57 \\
UniMER CPE & 5,921 & 49.99 & \textbf{91.33} & 90.08 & 46.20 & 80.13 & 49.01 & 64.77 & 71.57 & 74.05 \\
UniMER SCE & 4,742 & 87.58 & 87.64 & \textbf{87.79} & 79.34 & 84.87 & 73.99 & 81.94 & 83.97 & 84.96 \\
\midrule
UniMER HWE & 6,332 & 67.48 & 69.66 & 71.26 & 98.40$^\dagger$ & 92.89$^\dagger$ & 62.01 & 77.13 & 77.95 & \textbf{79.22} \\
CROHME 2014 & 981 & 71.56 & 56.47 & 61.47 & 98.47$^\dagger$ & 97.35$^\dagger$ & 8.94 & 84.20 & 86.14 & \textbf{86.95} \\
CROHME 2016 & 1,147 & 71.58 & 59.29 & 63.56 & 99.91$^\dagger$ & 98.43$^\dagger$ & 12.62 & 84.05 & 83.35 & \textbf{84.92} \\
CROHME 2019 & 1,199 & 71.14 & 56.46 & 60.97 & 100.00$^\dagger$ & 98.50$^\dagger$ & 9.07 & 84.57 & 85.24 & \textbf{86.57} \\
CROHME 2023 & 2,300 & 73.04 & 63.00 & 72.43 & 97.30$^\dagger$ & 95.48$^\dagger$ & 20.05 & 79.43 & \textbf{82.91} & \textbf{82.91} \\
HME100K test & 24,607 & 62.83 & 59.32 & 63.34 & 98.22$^\dagger$ & 91.66$^\dagger$ & 84.52$^\dagger$ & 70.61 & 72.14 & \textbf{72.81} \\
MathWriting test & 7,644 & 49.54 & 49.54 & 54.40 & 69.74 & 67.19 & 20.85 & 70.07 & 68.89 & \textbf{71.65} \\
\bottomrule
\end{tabular}
\caption{Master public benchmark evaluation (\expcdm{} \%, evaluated uniformly under normalizer v0.5 in one harness using each model's documented inference settings). Abbreviations denote GLM-OCR (GLM), PaddleOCR-VL (PVL), TexTeller~3.0 (TT-3.0), TexTeller\_en (TT-en), and Pix2Text MFR~1.5 (P2T). Student runs on CPU with INT8 ONNX and KaTeX repair, Teacher runs as Q8\_0 GGUF, and Cascade applies the development-fitted policy without deadline interruption (live deadline behavior is timed in Section~\ref{sec:res-latency}). Entries marked $^\dagger$ carry a verified memorization signal (Section~\ref{sec:leak-baselines}), and bold indicates the highest score in each row among uncontaminated results. Table~\ref{tab:crit2} pools only items scored by every compared model, so pooled rates can differ in the second decimal.}
\label{tab:public}
\end{table}

\begin{table}[tbp]
\centering
\footnotesize
\setlength{\tabcolsep}{4pt}
\begin{tabular}{@{}lr>{\columncolor{s2tband}}r>{\columncolor{s2tband}}rrrr@{}}
\toprule
\textbf{Evaluation pool} & $n$ & \textbf{Student} & \textbf{Cascade} & \textbf{TexTeller 3.0} & \textbf{TexTeller\_en} & \textbf{Pix2Text} \\
\midrule
Typeset (UniMER SPE, CPE, SCE) & 17,352 & 80.00 & 82.71 & 69.17 & \textbf{85.19} & 73.52 \\
Handwritten, MathWriting$^a$ & 7,643 & 70.06 & \textbf{71.65} & 69.74 & 67.19 & n/a \\
Handwritten, CROHME and MathWriting$^b$ & 13,209 & 75.27 & \textbf{77.22} & n/a & n/a & 18.06 \\
\midrule
Handwritten, all seven splits$^c$ & 44,145 & 72.94 & 75.05 & 93.37$^\dagger$ & 88.28$^\dagger$ & 61.41$^\dagger$ \\
\bottomrule
\end{tabular}

\medskip
\begin{tabular}{@{}lrrr@{}}
\toprule
\textbf{Ours minus baseline (clean pools)} & \textbf{TexTeller 3.0} & \textbf{TexTeller\_en} & \textbf{Pix2Text MFR 1.5} \\
\midrule
Student, typeset & $\mathbf{+10.83}$ \ci{+10.14}{+11.53} & $-5.19$ \ci{-5.79}{-4.60} & $\mathbf{+6.49}$ \ci{+5.90}{+7.07} \\
\rowcolor{s2tband}Cascade, typeset & $\mathbf{+13.53}$ \ci{+12.82}{+14.25} & $-2.49$ \ci{-3.08}{-1.90} & $\mathbf{+9.20}$ \ci{+8.52}{+9.86} \\
Student, handwritten & $+0.33$ \ci{-0.82}{+1.45} & $\mathbf{+2.88}$ \ci{+1.74}{+3.98} & $\mathbf{+57.20}$ \ci{+56.33}{+58.08} \\
\rowcolor{s2tband}Cascade, handwritten & $\mathbf{+1.91}$ \ci{+0.79}{+3.02} & $\mathbf{+4.46}$ \ci{+3.32}{+5.56} & $\mathbf{+59.16}$ \ci{+58.28}{+60.03} \\
\bottomrule
\end{tabular}
\caption{Head-to-head comparison against open local recognizers on items scored by every compared model (\expcdm{} \%) with paired bootstrap 95\% confidence intervals (10,000 resamples). Bold differences denote intervals strictly above zero, and student predictions include deterministic KaTeX repair. $^a$Clean for TexTeller. $^b$Clean for Pix2Text MFR~1.5. $^c$Reported for reference, where $^\dagger$ marks pools containing leaked splits for that baseline (Table~\ref{tab:leak-summary}).}
\label{tab:crit2}
\end{table}

\paragraph{Leading open multimodal LLMs across every handwriting benchmark.} As shown in Table~\ref{tab:public}, every tier of screen2tex surpasses GLM-OCR, PaddleOCR-VL-1.6, and PaddleOCR-VL-1.8 across all seven public handwriting benchmarks, despite the CPU student using 9 to 13 times fewer parameters. The cascade achieves the top uncontaminated accuracy on every single handwritten split. Furthermore, as detailed with full paired bootstrap intervals in Table~\ref{tab:app-public}, the cascade consistently outperforms the 1.3B teacher alone across HME100K, MathWriting, UniMER HWE, and pooled CROHME while adding 1.6 to 2.5 percentage points over the student alone. Because both models train independently on ground-truth labels rather than through distillation, their error distributions remain complementary, allowing high-confidence student outputs to resolve cases the larger teacher misses.

\paragraph{Strong gains over open local tools on clean pools.} On uncontaminated pools in Table~\ref{tab:crit2}, the screen2tex cascade leads in five of six paired comparisons, outperforming TexTeller~3.0 by 13.53 points and Pix2Text MFR~1.5 by 9.20 points on typeset formulas while surpassing all three local baselines on handwriting, including a 59.16-point margin over Pix2Text MFR~1.5 and 4.46 points over TexTeller\_en. Running standalone on CPU with roughly one third of TexTeller's parameters at 104.4M versus 298M and nearly tenfold lower p95 latency, the student alone leads TexTeller~3.0 and Pix2Text on typeset formulas, leads TexTeller\_en and Pix2Text on handwriting, and matches TexTeller~3.0 on MathWriting. Across all seven pooled handwriting splits without leakage filtering covering 44,145 items, our student reaches 72.94\% and our cascade 75.05\%, whereas contaminated baseline numbers reflect the test-set overlap audited in Section~\ref{sec:leak-baselines}. Spot-checks confirm high typographic precision as well. On MathWriting, 94.0\% of the student's $\text{CDM}=1$ outputs match the reference pixel for pixel, and on UniMER CPE only 7 of 50 sampled $\text{CDM}=1$ student outputs exhibit minor font-style differences compared with 10 of 50 for TexTeller\_en. Render-exact gains mirror \expcdm{} gains over the 20.9M variant across every public split.

\paragraph{Typeset benchmark breakdown.} Examining the three UniMER typeset subsets highlights the complementary strengths of the student and cascade.
\begin{itemize}
  \item \textbf{Complex printed formulas (UniMER CPE).} Scaling student capacity from 20.9M to 104.4M with long-formula data produced a 16.95-point jump on CPE, including 19.91 points on formulas exceeding 150 tokens, and boosted KaTeX render validity from 91.35\% to 98.51\% while nearly halving runaway rate from 1.69\% to 0.96\%. Selective escalation routes 80.6\% of dense CPE formulas to the teacher and raises cascade accuracy by another 9.30 points to 74.05\%, surpassing TexTeller~3.0 and Pix2Text MFR~1.5 by over 25 points (Table~\ref{tab:public}). On formulas exceeding 150 tokens across 4,466 items, the cascade reaches 73.20\% versus 44.42\% for TexTeller~3.0 and 44.51\% for Pix2Text, while on 61 to 150 tokens across 1,389 items the student alone reaches 81.79\% versus 52.27\% and 63.93\% respectively.
  \item \textbf{Simple printed formulas (UniMER SPE).} On concise printed typography, the compact 104.4M CPU student reaches 91.82\% \expcdm{}, surpassing base GLM-OCR, TexTeller~3.0, TexTeller\_en by 2.03 points, and our own 1.3B teacher. Consistent with this strength, across 2,000 unseen UniMER-1M development renders the student outperforms the teacher from 21 to 150 tokens, leading by 6.35 points in the 61 to 150 token band.
  \item \textbf{Screen captures (UniMER SCE).} On screen-captured formulas, the cascade reaches 84.96\% \expcdm{}, outperforming TexTeller~3.0 by 5.62 points and Pix2Text MFR~1.5 by 10.97 points while matching 298M-parameter TexTeller\_en at a fraction of the model footprint and CPU latency.
\end{itemize}

\subsection{Performance Across Input Scenarios}
\label{sec:res-scenarios}

Table~\ref{tab:scenarios} summarizes end-to-end \expcdm{} across all six measured input modalities spanning real document pages, screen captures, synthetic screen renders, digital ink, and handwritten photographs. Both tiers maintain balanced, high accuracy across every modality, and selective GPU escalation improves upon the standalone CPU student in every single scenario.

\begin{table}[htbp]
\centering
\small
\begin{tabular}{@{}llr>{\columncolor{s2tband}}r>{\columncolor{s2tband}}rr@{}}
\toprule
\textbf{Input scenario} & \textbf{Evaluation set} & $n$ & \textbf{Student} & \textbf{Cascade} & \textbf{Cascade gain} \\
\midrule
Real arXiv PDF pages & \texttt{dev\_typeset\_pdfcrop\_v2} & 1,998 & 94.84 & \textbf{95.30} & $+0.46$ \\
Screen captures & UniMER SCE & 4,742 & 81.94 & \textbf{84.96} & $+3.02$ \\
Synthetic screen renders & \texttt{dev\_typeset\_v1} & 1,990 & 80.25 & \textbf{84.32} & $+4.07$ \\
\midrule
Handwriting, digital ink & CROHME 2014 to 2023 & 5,627 & 82.30 & \textbf{84.81} & $+2.51$ \\
Handwriting photographs & HME100K test & 24,607 & 70.61 & \textbf{72.81} & $+2.20$ \\
Handwriting, digital ink & MathWriting test & 7,644 & 70.07 & \textbf{71.65} & $+1.58$ \\
\bottomrule
\end{tabular}
\caption{End-to-end recognition accuracy (\expcdm{} \%) across six measured typeset and handwritten input scenarios, comparing the standalone 104.4M CPU student against the GPU-assisted cascade.}
\label{tab:scenarios}
\end{table}

\subsection{End-to-End Latency}
\label{sec:res-latency}

\paragraph{CPU-only profile on emulated cores and laptop hardware.} Table~\ref{tab:r1} details end-to-end CPU latency percentiles across systems on four pinned cores alongside direct consumer laptop measurements across token-length strata and 12-megapixel phone photographs. Over 1,083 timed end-to-end calls on four pinned cores with four ONNX Runtime threads, the 104.4M student answers at a median of 0.165\,s, a p95 of 0.419\,s, and a p99 of 0.530\,s, while the repetition guard halts the lone looping item after 259 repeats and one rare full-length item reaches 2.7 to 3.2\,s. Executed on the exact same cores and items without a KaTeX check, TexTeller~3.0 ONNX runs 9.8 times slower than our student at p95, and Pix2Text MFR~1.5 ONNX runs 7.8 times slower at p95, slowed on long typeset formulas by lacking a decoder KV cache. Both open local baselines exceed our 1.5\,s budget by more than a factor of two, whereas our ultra-light 20.9M student reaches 0.146\,s p95.

\begin{table}[htbp]
\centering
\small
\begin{tabular}{@{}lrrrrr@{}}
\toprule
\textbf{System and stratum} & \textbf{Calls} & \textbf{p50 (s)} & \textbf{p95 (s)} & \textbf{p99 (s)} & \textbf{Max (s)} \\
\midrule
\multicolumn{6}{@{}l}{\emph{screen2tex Student (104.4M, INT8 ONNX), emulated four-core CPU}} \\
\rowcolor{s2tband}Handwritten & 363 & 0.152 & \textbf{0.190} & 0.249 & 0.296 \\
\rowcolor{s2tband}Typeset, all & 720 & 0.195 & \textbf{0.458} & 0.555 & 3.191 \\
\quad $\le 20$ tokens & 180 & 0.120 & 0.162 & 0.170 & 0.186 \\
\quad 21 to 60 tokens & 180 & 0.166 & 0.206 & 0.216 & 0.221 \\
\quad 61 to 150 tokens & 180 & 0.232 & 0.339 & 0.424 & 0.490 \\
\quad $>150$ tokens & 180 & 0.349 & 0.540 & 2.766 & 3.191 \\
\midrule
\multicolumn{6}{@{}l}{\emph{screen2tex Student (104.4M, INT8 ONNX), consumer laptop (Intel Core i9-12900K, four threads)}} \\
\rowcolor{s2tband}Handwritten & 363 & 0.124 & \textbf{0.152} & 0.169 & 0.182 \\
\rowcolor{s2tband}Typeset, all & 720 & 0.185 & \textbf{0.561} & 0.741 & 5.442 \\
\quad $\le 20$ tokens & 180 & 0.081 & 0.130 & 0.135 & 0.138 \\
\quad 21 to 60 tokens & 180 & 0.142 & 0.200 & 0.218 & 0.223 \\
\quad 61 to 150 tokens & 180 & 0.226 & 0.330 & 0.377 & 0.386 \\
\quad $>150$ tokens & 180 & 0.420 & 0.707 & 5.385 & 5.442 \\
\rowcolor{s2tband}12-megapixel phone photos & 90 & 0.192 & \textbf{0.228} & 0.246 & 0.251 \\
\midrule
\multicolumn{6}{@{}l}{\emph{Open local tools on identical four pinned CPU cores}} \\
TexTeller~3.0 (ONNX), all & 361 & 1.004 & 4.123 & 5.981 & 23.540 \\
\quad Typeset & 240 & 1.526 & 4.311 & 7.096 & 23.540 \\
\quad Handwritten & 121 & 0.812 & 1.093 & 1.403 & 1.553 \\
Pix2Text MFR~1.5 (ONNX), all & 361 & 0.299 & 3.281 & 4.954 & 6.738 \\
\quad Typeset & 240 & 0.510 & 3.801 & 5.203 & 6.738 \\
\quad Handwritten & 121 & 0.230 & 0.473 & 0.733 & 5.115 \\
\midrule
\multicolumn{6}{@{}l}{\emph{Multimodal LLMs on identical four pinned CPU cores}} \\
Teacher Q8\_0 GGUF (llama.cpp), all & 361 & 1.105 & 10.441 & 35.021 & 785.511 \\
\quad Typeset & 240 & 1.215 & 6.138 & 15.399 & 22.907 \\
\quad Handwritten & 121 & 1.057 & 23.171 & 61.208 & 785.511 \\
PaddleOCR-VL-1.6 (transformers, BF16), all & 361 & 5.215 & 61.471 & 167.495 & 273.313 \\
\quad Typeset & 240 & 7.729 & 67.044 & 222.119 & 273.313 \\
\quad Handwritten & 121 & 3.384 & 32.050 & 57.851 & 63.188 \\
\bottomrule
\end{tabular}
\caption{End-to-end latency in seconds on four pinned cores of an AMD Threadripper PRO 7975WX (four threads) and on a consumer laptop. Student timings span three repeats of 361 items with KaTeX validation included (plus 30 synthesized 12-megapixel photos on the laptop benchmark). Open local tools and multimodal LLMs ran the same 361 items after 20 warm-up calls on each system's CPU path (with KaTeX check on the teacher and without one on baselines). TexTeller\_en shares TexTeller~3.0's exact architecture and size and was not timed separately.}
\label{tab:r1}
\end{table}

To verify real-world laptop performance cleanly without heavy dependencies, we packaged a standalone latency benchmark combining our INT8 ONNX student, a PyTorch-free runtime, in-process KaTeX execution via QuickJS, all 361 latency items, and 30 synthesized 12-megapixel smartphone photographs. On the emulated four-core host, this standalone benchmark reproduced every single LaTeX output verbatim at 0.390\,s p95 overall and 0.217\,s p95 on 12-megapixel photos. Executed directly on an Intel Core i9-12900K consumer laptop with four threads, it achieved an overall p95 of 0.508\,s across 1,173 timed calls, keeping handwriting, typeset, and 12-megapixel photo latencies well below the 1.5\,s budget (Table~\ref{tab:r1}). On the same laptop, the 20.9M variant achieved 0.132\,s p95, beating the 0.153\,s emulated baseline.

\paragraph{GPU-assisted cascade profile and bounded-deadline guarantee.} Running the student on four pinned CPU cores with the Q8\_0 teacher on one GPU achieves an overall p50 of 0.173\,s and p95 of 0.676\,s on the latency benchmark, specifically 0.732\,s on typeset and 0.236\,s on handwriting. Timed across 500 randomly sampled items from every public benchmark over three repeats totaling 15,000 calls (Appendix~\ref{app:tables}), live cascade p95 latency stays at or below 0.38\,s on every handwriting split, 0.42\,s on UniMER SPE, 0.22\,s on UniMER SCE, and 1.45\,s on UniMER CPE, where 84\% of dense expressions escalate to the teacher. Enforcing our hard 1.45\,s deadline over streamed responses fired on just 92 of 15,000 live calls, or 0.6\% with 86 of them on dense CPE expressions, reproducing every offline routing decision identically, leaving accuracy completely unchanged across nine of ten splits, and retaining 71.60\% \expcdm{} versus 74.80\% offline on the sampled CPE subset while guaranteeing strictly bounded interactive response times.

\paragraph{Multimodal LLMs on CPU and GPU for scale.} GPU acceleration makes billion-parameter models fast, achieving 0.072\,s p50 and 0.295\,s p95 for our Q8\_0 teacher in llama.cpp and 0.096\,s p50 and 0.424\,s p95 for base GLM-OCR BF16 in vLLM. CPU-only execution, however, confirms why a compact student tier is indispensable (Table~\ref{tab:r1}). On the exact same four CPU cores, our Q8\_0 teacher runs 25 times slower than the student at p95, with a 3310$\times$2245 handwriting scan requiring 13 minutes due to up to 12,288 visual tokens, while BF16 PaddleOCR-VL-1.6 runs 147 times slower at p95, with long 0.5 to 1 megapixel formulas taking 3.6 to 4.6 minutes each.

\subsection{Parameter Count and Storage Footprint}
\label{sec:res-size}

\begin{figure}[tbp]
\centering
\includegraphics[width=\linewidth]{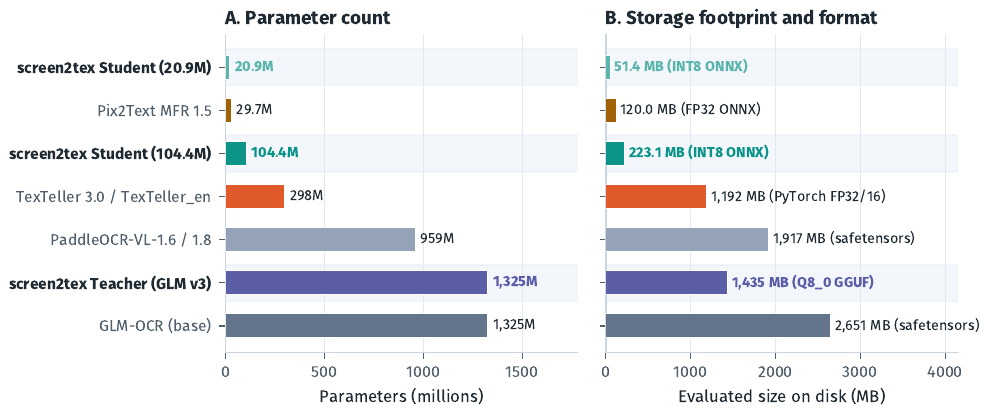}
\caption{Parameter count (Panel~A, counted directly from model weights) and evaluated storage footprint on disk (Panel~B, with runtime format) across all models. Student ONNX footprints include both decoder variants (with and without multi-token heads), and GLM-OCR parameter counts include untied embeddings (91M each) and one next-token prediction layer.}
\label{fig:size}
\end{figure}

Figure~\ref{fig:size} contrasts parameter counts and evaluated on-disk footprints across all seven architectures. Quantizing linear layers to INT8 gives the shipped 104.4M student a compact 223.1\,MB footprint on disk covering both plain and multi-token decoders, 5.3 times smaller than TexTeller and 8.6 times smaller than PaddleOCR-VL. The 20.9M student requires just 51.4\,MB on disk, less than half the storage of FP32 Pix2Text MFR~1.5 while delivering comparable accuracy on complex printed formulas (47.83\% vs.\ 49.01\% on UniMER CPE) and substantially stronger handwriting accuracy. For GPU escalation, Q8\_0 GGUF quantization reduces our 1,325M-parameter teacher from 2,651\,MB in safetensors down to 1,435\,MB with zero accuracy loss.

\subsection{Summary of Design Objective Attainment}
\label{sec:res-status}

Reviewing our empirical outcomes against the four design objectives established in Section~\ref{sec:intro} confirms that screen2tex achieves a compelling balance of speed, accuracy, modality breadth, and reliability.
\begin{itemize}
  \item \textbf{Interactive local CPU latency.} The shipped 104.4M student achieves 0.419\,s p95 on four emulated laptop cores and 0.508\,s p95 on an Intel Core i9-12900K consumer laptop, one third of the 1.5\,s budget, outpacing TexTeller~3.0 and Pix2Text MFR~1.5 by 7.8 to 9.8 times on identical hardware (Table~\ref{tab:r1}).
  \item \textbf{Strong accuracy on clean benchmarks.} Every screen2tex tier outperforms GLM-OCR, PaddleOCR-VL-1.6, and PaddleOCR-VL-1.8 across all seven public handwriting benchmarks, and on uncontaminated open-local-tool pools the cascade leads in five of six paired comparisons, outperforming TexTeller~3.0 and Pix2Text MFR~1.5 on typeset formulas and surpassing all three open local recognizers on handwriting (Table~\ref{tab:crit2}).
  \item \textbf{Broad input modality coverage.} Across all six evaluated real-world scenarios in Table~\ref{tab:scenarios}, the cascade maintains strong accuracy across both digital typography and handwriting, improving over the standalone CPU student in every modality.
  \item \textbf{High syntactic and decoding reliability.} Integrated KaTeX validation, deterministic repair, and the online repetition guard yield 99.67\% typeset and 100.0\% handwritten render validity on development sets, alongside 99.33\% on public typeset splits, while holding runaway generation to 0.15\% typeset across 6 items and 0.0\% handwritten on development benchmarks, and 0.40\% across public typeset splits.
\end{itemize}

\section{Deployment in OpenMathpix}
\label{sec:deploy}

OpenMathpix\footnote{\url{https://github.com/JhuoW/OpenMathpix}, release latest.} is an open-source desktop application designed to transcribe any on-screen formula into editable LaTeX directly on the user's computer. Its product architecture embodies the exact engineering principles driving screen2tex, namely sub-second CPU responsiveness, complete local execution, and zero cloud transmission of user screenshots. This section describes the desktop workflow, runtime worker integration, end-to-end latency in TypeScript, and open artifact release.

\paragraph{User workflow and local privacy.} Pressing \texttt{Ctrl+Shift+S} inside any desktop application allows the user to draw a bounding box around a formula in a PDF viewer, slide deck, web browser, lecture video frame, or scanned notebook and immediately receive validated LaTeX on the clipboard. Users may also paste or drag images directly into the application window. Recognized formulas can be exported as raw LaTeX, inline or display math (\texttt{\$\ldots\$}, \texttt{\$\$\ldots\$\$}, \texttt{\textbackslash[\ldots\textbackslash]}), an \texttt{equation} environment, or MathML that pastes directly into Microsoft Word as an editable native equation, as well as PNG or SVG graphics. An interactive live KaTeX preview enables instant inspection alongside a searchable local history. Staying resident in the background, OpenMathpix keeps every captured image strictly on device during local recognition, connecting to the network solely when downloading revision-pinned models or checking for updates, while an optional PaddleOCR endpoint is enabled only when the user explicitly opts into full-page document parsing.

\paragraph{Worker process integration.} Local formula inference executes inside an isolated Electron utility process powered by ONNX Runtime's Node.js CPU execution provider, cleanly separating the visual encoder session and cached decoder session. Model artifacts are fetched once from Hugging Face or a configured mirror, verified by commit revision and SHA-256 checksum, loaded strictly on demand, and released automatically after idle intervals to conserve desktop memory. The screen2tex student maps directly onto this architecture as an INT8 ONNX encoder and cached decoder step executing at batch size 1 on CPU (Section~\ref{sec:system}). At 223.1\,MB on disk, the 104.4M student fits comfortably alongside existing local models in OpenMathpix, including Pix2Text MFR~1.5 at 120\,MB and TexTeller's quantized desktop bundle at roughly 320\,MB, while the 20.9M variant occupies just 51.4\,MB. Wrapping these two ONNX sessions, our TypeScript port of the screen2tex runtime implements foreground ink cropping, verified blockwise parallel decoding, the online repetition guard, and deterministic syntax repair powered directly by the KaTeX engine already bundled inside OpenMathpix for live previews.

\paragraph{Desktop worker latency and parity.} OpenMathpix's existing local engines use the same Pix2Text MFR~1.5 and TexTeller weights benchmarked in Table~\ref{tab:r1}. On four emulated laptop cores, the 104.4M screen2tex student completes end-to-end recognition at 0.419\,s p95 compared with 3.281\,s for Pix2Text MFR~1.5 and 4.123\,s for TexTeller~3.0. On dense typeset formulas exceeding 150 tokens, where both earlier engines surpass 1.5\,s, the 104.4M student maintains a 0.540\,s p95 and the 20.9M variant finishes every item in under 0.25\,s. Validated directly inside OpenMathpix's Electron recognition worker on a consumer laptop across all 391 benchmark images, comprising 361 formulas plus 30 12-megapixel phone photos, our TypeScript runtime executing the 20.9M student achieved a p50 latency of 0.045\,s and a p95 latency of 0.158\,s, closely tracking the 0.132\,s p95 of our Python runtime on the exact same machine. It added only 2\,ms of inter-process communication overhead at p95 and reproduced the exact LaTeX string of the Python runtime on 100\% of test images. Because the 104.4M student exposes the identical ONNX encoder-decoder graph interface, tokenizer, and preprocessing schema, it plugs directly into this verified worker pipeline.

\paragraph{Open-source artifact release.} OpenMathpix is distributed as open-source software, and both quantized student checkpoints are published openly on Hugging Face for local deployment, specifically the 104.4M student\footnote{\url{https://huggingface.co/wei2hu0/screen2tex-student-104m}} and the 20.9M student\footnote{\url{https://huggingface.co/wei2hu0/screen2tex-student}}. Each repository provides the three INT8 ONNX model graphs, tokenizer vocabulary, and preprocessing configuration byte-identical to the checkpoints evaluated throughout this report.

\newsavebox{\robustbox}
\newcommand{\fitmath}[2]{%
  \sbox{\robustbox}{$\displaystyle #2$}%
  \ifdim\wd\robustbox>#1\relax\resizebox{#1}{!}{\usebox{\robustbox}}\else\usebox{\robustbox}\fi}
\newcommand{\okmark}{\textcolor{s2tteal}{\checkmark}}
\newcommand{\badmark}{\textcolor{s2talert}{$\boldsymbol{\times}$}}
\newcommand{\goodtag}[1]{{\sffamily\footnotesize\color{s2tteal}#1}}
\newcommand{\badtag}[1]{{\sffamily\footnotesize\color{s2talert}#1}}
\newcommand{\caprow}[5]{%
  \noindent\begin{minipage}[c]{6.2cm}\centering #1\end{minipage}\hfill
  \begin{minipage}[c]{10.1cm}
    \begin{tabular}{@{}m{1.85cm}@{}m{6.0cm}@{\hspace{4pt}}>{\raggedleft\arraybackslash}m{2.1cm}@{}}
      {\sffamily\bfseries\footnotesize screen2tex} & #2 & #3 \\[12pt]
      {\sffamily\bfseries\footnotesize TexTeller~3.0} & #4 & #5 \\
    \end{tabular}
  \end{minipage}\par}
\newcommand{\roomfor}[1]{\par\begingroup\dimen0=\dimexpr\pagegoal-\pagetotal\relax
  \ifdim\dimen0<#1\relax\newpage\fi\endgroup}

\subsection{\texorpdfstring{\new{Robustness to Real Desktop Captures}}{Robustness to Real Desktop Captures}}
\label{sec:deploy-robust}

\begingroup\color{s2tnew}
A formula captured from a live desktop rarely looks like a benchmark image. The selection rectangle takes in the equation number or a line of the surrounding sentence, the user drags it generously or simply grabs the whole screen, and the editor, browser, or PDF reader runs in a dark theme. We therefore compared the shipped 104.4M student with TexTeller~3.0 inside OpenMathpix itself, with both recognizers running in the same recognition worker exactly as the application ships them, namely the screen2tex INT8 ONNX graphs under our TypeScript runtime and TexTeller's quantized desktop bundle behind the application's port of its upstream inference transform. A transcription counts as correct under \emph{rendered-structure match}. Prediction and reference are both rendered by KaTeX to MathML and reduced to the sequence of drawn symbols and layout operators (fractions, scripts, radicals, limits, accents, and table rows), and the two sequences must be identical. Spacing, delimiter sizing, redundant braces, the choice of environment, and font variants do not enter the comparison, so equivalent LaTeX spellings score identically while a single dropped or substituted symbol counts as an error.

\begin{table}[htbp]
\color{s2tnew}\captionsetup{font={small,color=s2tnew}}
\centering
\small
\begin{tabular}{@{}lr>{\columncolor{s2tband}}rr@{}}
\toprule
\textbf{In-application test} & $n$ & \textbf{screen2tex 104.4M} & \textbf{TexTeller 3.0} \\
\midrule
UniMER-Test sample, all four subsets$^a$ & 1,188 & \textbf{77.6} & 74.7 \\
\quad Typeset subsets (SPE, CPE, SCE) & 888 & \textbf{79.5} & 68.1 \\
Paper-style captures$^b$ & 1,372 & 93.6 & \textbf{96.4} \\
\quad 90 everyday formulas & 900 & \textbf{98.1} & 97.8 \\
\midrule
Numbered equation, bare formula returned & 90 & \textbf{64.4} & 0.0 \\
Formula inside a whole-screen capture & 30 & 100.0 & 100.0 \\
Dark-theme captures & 60 & \textbf{85.0} & 0.0 \\
\midrule
Output compiles under pdfLaTeX$^c$ & 1,200 & \textbf{98.8} & 95.0 \\
\bottomrule
\end{tabular}
\caption{In-application comparison of the shipped 104.4M student and TexTeller~3.0, both running inside the OpenMathpix recognition worker (rendered-structure match, \%, with bold marking the higher value in each row). $^a$1,200 images sampled evenly from the four UniMER-Test subsets, excluding 12 whose reference KaTeX cannot render. The sample contains 300 HWE images, a split on which TexTeller~3.0 carries a verified memorization signal (Table~\ref{tab:leak-summary}), and the typeset row pools the three subsets that are clean for both systems. $^b$149 formulas, 90 everyday textbook formulas and 59 UniMER references, typeset by pdfLaTeX at 10\,pt and rasterized at five zoom levels from 100\% to 300\%, in four font families, and with tight and wide margins. $^c$Share of the 1,200 outputs on the UniMER-Test sample that compile inside \texttt{\textbackslash[\ldots\textbackslash]} in a document loading only \texttt{amsmath} and \texttt{amssymb}.}
\label{tab:app-accuracy}
\end{table}

Table~\ref{tab:app-accuracy} summarizes the comparison. screen2tex leads on the UniMER-Test sample at 77.6\% against 74.7\%, and by 11.4 points on its three typeset subsets at 79.5\% against 68.1\%, reproducing inside the application the clean-pool typeset lead of Table~\ref{tab:crit2}. On formulas typeset in the classic article style both recognizers are strong, and screen2tex reaches 98.1\% on the 90 everyday textbook formulas. The two systems separate sharply on the captures that depart from a tightly cropped, dark-on-white formula. Table~\ref{tab:capture-conditions} breaks these conditions down, and we examine them in turn using the actual captures and the actual strings each recognizer returned.

\begin{table}[!htbp]
\color{s2tnew}\captionsetup{font={small,color=s2tnew}}
\centering
\small
\setlength{\tabcolsep}{4.5pt}
\begin{tabular}{@{}llr>{\columncolor{s2tband}}rr@{}}
\toprule
\textbf{Capture condition} & \textbf{Outcome counted} & $n$ & \textbf{screen2tex} & \textbf{TexTeller 3.0} \\
\midrule
\multicolumn{5}{@{}l}{\emph{Color theme, the same 60 formulas}} \\
Dark theme & formula correct & 60 & \textbf{85.0} & 0.0 \\
Dark theme, enlarged $2\times$ & formula correct & 60 & \textbf{78.3} & 0.0 \\
Dark theme, colors inverted & formula correct & 60 & \textbf{83.3} & 66.7 \\
Light theme & formula correct & 60 & \textbf{91.7} & 90.0 \\
\midrule
\multicolumn{5}{@{}l}{\emph{Imprecise selection, everyday formulas typeset at 10\,pt and captured at 150\% zoom}} \\
Equation number inside the capture & bare formula, number removed & 90 & \textbf{64.4} & 0.0 \\
 & formula correct, with or without number & 90 & 97.8 & \textbf{98.9} \\
Line of prose above and below & one well-formed expression, formula intact & 90 & \textbf{94.4} & 81.1 \\
White canvas up to $8\times$ the formula & formula correct & 60 & 100.0 & 100.0 \\
Whole screen, 1920$\times$1080 and 3840$\times$2160 & formula correct & 30 & 100.0 & 100.0 \\
\bottomrule
\end{tabular}
\caption{Controlled capture conditions inside OpenMathpix (\% of captures, with bold marking the higher value in each row). The color-theme block renders the same 60 UniMER SPE formulas four ways, where the light-theme captures are set at 16 and 24\,px and the dark-theme captures at 16\,px. The imprecise-selection block varies only what the selection rectangle contains. The canvas rows place 15 formulas at unchanged size on the original crop and on canvases two, four, and eight times its width and height, and on two otherwise empty full screens.}
\label{tab:capture-conditions}
\end{table}

\roomfor{16.5cm}
\paragraph{Dark-theme captures.} We rendered 60 formulas from the UniMER SPE references with KaTeX in Chromium at 16\,px in the colors of the Visual Studio Code dark theme, light gray \texttt{\#d4d4d4} text on a \texttt{\#1e1e1e} background, and captured each one as an image between 53 and 740\,px wide. screen2tex reads 51 of the 60 captures correctly (85.0\%). TexTeller~3.0 reads none of them. It returns no formula at all for 4 captures and a wrong formula for the other 56, and 16 of those 56 pass the application's low-confidence check, so the user receives a plausible-looking wrong formula without any warning. Figure~\ref{fig:dark-examples} shows seven of the captures with both transcriptions. TexTeller's answers are not near misses. It keeps the coarse layout of a fraction or a pair of parentheses and replaces the symbols, turning $\Sigma''(E)$ into two boxed numbers (\cmd{boxed\{2\}} \cmd{boxed\{13\}}), $q(z)=a+c_k(z-z_0)^k$ into $g(z)=0+g(z-z_0)$, a Galois group into a product of three unrelated letters, and symbolic summation limits into invented numbers, and it fills longer outputs with trigonometric functions that the capture never contained. Even its closest answer in the whole set, the reaction in the fourth row, changes two symbols. screen2tex returns the formula from the very same pixels.

\begin{figure}[!htbp]
\color{s2tnew}\captionsetup{font={small,color=s2tnew}}
\centering
\small
\setlength{\tabcolsep}{4pt}
\begin{tabular}{@{}m{5.0cm}m{4.95cm}@{\hspace{2pt}}m{0.4cm}m{4.95cm}@{\hspace{2pt}}m{0.4cm}@{}}
\toprule
\textbf{Dark-theme capture (input)} & \multicolumn{2}{@{}l}{\textbf{screen2tex 104.4M}} & \multicolumn{2}{l@{}}{\textbf{TexTeller 3.0}} \\
\midrule
\includegraphics[width=39.1bp]{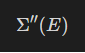} & \fitmath{4.95cm}{\Sigma^{\prime\prime}(E)} & \okmark & \fitmath{4.95cm}{\boxed{2} \boxed{13}} & \badmark \\[5pt]
\includegraphics[width=86.5bp]{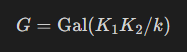} & \fitmath{4.95cm}{G=\operatorname{Gal}(K_{1}K_{2}/k)} & \okmark & \fitmath{4.95cm}{G=G_{2} \left( T_{1}T_{2}T_{3} \right)} & \badmark \\[5pt]
\includegraphics[width=99.8bp]{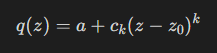} & \fitmath{4.95cm}{q(z)=a+c_{k}(z-z_{0})^{k}} & \okmark & \fitmath{4.95cm}{g \left( z \right)=0+g \left( z-z_{0} \right)} & \badmark \\[5pt]
\includegraphics[width=89.7bp]{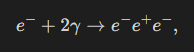} & \fitmath{4.95cm}{e^{-}+2\gamma\to e^{-}e^{+}e^{-},} & \okmark & \fitmath{4.95cm}{e^{-}+2y \rightarrow e^{-}e^{ \pm}e^{-},} & \badmark \\[5pt]
\includegraphics[width=76.4bp]{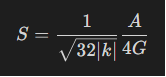} & \fitmath{4.95cm}{S=\frac{1}{\sqrt{32|k|}}\frac{A}{4G}} & \okmark & \fitmath{4.95cm}{S= \frac{1}{ \sqrt{32 \frac{1}{43}}} \frac{4}{43}} & \badmark \\[9pt]
\includegraphics[width=117.3bp]{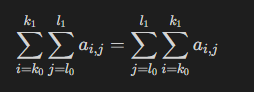} & \fitmath{4.95cm}{\sum_{i=k_{0}}^{k_{1}}\sum_{j=l_{0}}^{l_{1}}a_{i,j}=\sum_{j=l_{0}}^{l_{1}}\sum_{i=k_{0}}^{k_{1}}a_{i,j}} & \okmark & \fitmath{4.95cm}{\sum_{i=3}^{10} \sum_{j=6}^{11}a_{ij}= \sum_{i=6}^{10} \sum_{j=3}^{11}a_{ij}} & \badmark \\[9pt]
\includegraphics[width=139.4bp]{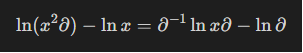} & \fitmath{4.95cm}{\ln(x^{2}\partial)-\ln x=\partial^{-1}\ln x\partial-\ln\partial} & \okmark & \fitmath{4.95cm}{\ln \left( \cos^{2} \theta \right)- \ln \pi= \partial^{-1} \ln \left( \cos \theta \right)- \ln \partial} & \badmark \\
\bottomrule
\end{tabular}
\caption{Seven of the 60 dark-theme captures with the transcription each recognizer returned inside OpenMathpix, typeset from the returned LaTeX string without edits. screen2tex reads 51 of the 60 captures correctly and TexTeller~3.0 reads none, replacing symbols and inventing numbers and trigonometric functions while keeping only the coarse layout.}
\label{fig:dark-examples}
\end{figure}

Table~\ref{tab:capture-conditions} isolates the cause with three controls on the same 60 formulas. Rendered dark on white, the two recognizers are level at 91.7\% and 90.0\%, so the formulas themselves are equally readable to both. Inverting the colors of the dark captures restores TexTeller to 66.7\%, whereas enlarging the dark captures twofold leaves it at 0.0\%. Polarity, not resolution, is what it cannot handle. Its input transform normalizes pixels around a mean of 0.95 and pads the frame with that near-white value, which presupposes dark ink on a white page. screen2tex stays between 78.3\% and 91.7\% across all four renderings, the direct result of two design decisions described earlier. The data engine draws training formulas under light, dark, GitHub-dark, and gray themes (Section~\ref{sec:data}), and the runtime pads every input with the image's own estimated background intensity instead of an assumed white (Section~\ref{sec:system}). Dark themes are a common choice in editors, browsers, and PDF readers, and on such screens screen2tex is the recognizer that works.

\roomfor{13cm}
\paragraph{Equation numbers inside the selection.} Display equations in papers carry a number at the right margin, and a quick selection takes it along. We typeset the 90 everyday formulas as numbered equations with pdfLaTeX and captured formula and number together. Both recognizers read the mathematics, at 97.8\% and 98.9\%. They differ in what they hand back. screen2tex returns the bare formula with the number removed for 58 of the 90 captures (64.4\%), ready to paste. TexTeller never does. All 90 of its outputs carry the number, written as trailing text after a run of \cmd{qquad} spaces, behind a hard-coded skip such as \texttt{\textbackslash hskip 85.358268pt(43)}, or on an extra \texttt{aligned} row (Figure~\ref{fig:eqno-examples}), and every one of them has to be edited by hand before the formula can be reused under its own number. This behavior is learned rather than post-processed. The data engine draws adjacent equation numbers into training captures while omitting them from the target label (Section~\ref{sec:data}), so the student learns that the number is not part of the formula.

\begin{figure}[!htbp]
\color{s2tnew}\captionsetup{font={small,color=s2tnew}}
\small
\caprow{\includegraphics[width=119.4bp]{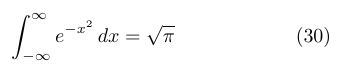}}
  {\fitmath{6.0cm}{\int_{-\infty}^{\infty}e^{-x^{2}}\,dx=\sqrt{\pi}}}{\goodtag{bare formula}}
  {\fitmath{6.0cm}{\int_{-\infty}^{\infty}e^{-x^{2}}\,dx=\sqrt{\pi}\qquad\qquad\qquad(30)}}{\badtag{number kept}}
\vspace{9pt}
\caprow{\includegraphics[width=131.3bp]{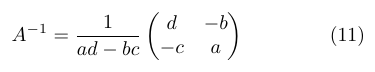}}
  {\fitmath{6.0cm}{A^{-1}=\frac{1}{ad-bc}\begin{pmatrix}d&-b\\-c&a\end{pmatrix}}}{\goodtag{bare formula}}
  {\fitmath{6.0cm}{A^{-1}=\frac{1}{ad-bc}\begin{pmatrix}d&-b\\ -c&a\end{pmatrix}\qquad\qquad\text{(11)}}}{\badtag{number kept}}
\vspace{9pt}
\caprow{\includegraphics[width=170.5bp]{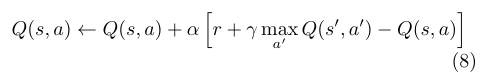}}
  {\fitmath{6.0cm}{Q(s,a)\gets Q(s,a)+\alpha\left[r+\gamma\max_{a^{\prime}}Q(s^{\prime},a^{\prime})-Q(s,a)\right]}}{\goodtag{bare formula}}
  {\fitmath{6.0cm}{\begin{aligned} Q(s,a)\gets Q(s,a)+\alpha\left[r+\gamma\max_{a^{ \prime}}Q(s^{\prime},a^{\prime})-Q(s,a)\right]\\ (8)\end{aligned}}}{\badtag{number kept}}
\caption{Selections that include the equation number, with the transcription each recognizer returned inside OpenMathpix, typeset from the returned LaTeX string without edits. screen2tex returns the bare formula while TexTeller~3.0 transcribes the number into its output, in the third example on an extra row.}
\label{fig:eqno-examples}
\end{figure}

\roomfor{8.5cm}
\paragraph{Surrounding prose inside the selection.} When the selection also catches the line of text above and below a display formula, screen2tex returns one well-formed expression holding the formula intact for 94.4\% of 90 captures, against 81.1\% for TexTeller. In 15 of the 90 captures TexTeller closes display math in the middle of its answer and opens a second block (Figure~\ref{fig:prose-example}). The result is no longer one expression, so it cannot be previewed, converted to MathML for Word, or placed inside \texttt{\$\ldots\$} or an \texttt{equation} environment. screen2tex keeps the whole capture in a single \texttt{array} or \texttt{split} that renders at once, with the formula on a row of its own.

\begin{figure}[!htbp]
\color{s2tnew}\captionsetup{font={small,color=s2tnew}}
\small
\caprow{\includegraphics[width=175.0bp]{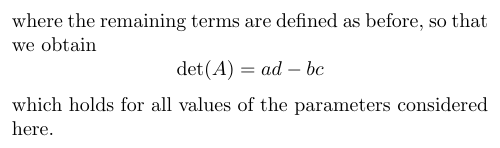}}
  {\fitmath{6.0cm}{\begin{array}{l}\text{where the remaining terms are defined as before, so that}\\\text{we obtain}\\\det(A)=ad-bc\\\text{which holds for all values of the parameters considered}\\\text{here.}\end{array}}}{\goodtag{one expression}}
  {\begin{minipage}{6.0cm}\raggedright
     \fitmath{6.0cm}{\begin{array}{l}\text{where the remaining terms are defined as before, so that}\\ \text{we obtain}\\ \qquad\qquad\qquad\qquad\qquad\det(A)=ad-bc\end{array}}\par\vspace{1pt}
     {\footnotesize\color{s2talert}\texttt{\textbackslash]\ \textbackslash[}\enspace display math closed and reopened}\par\vspace{1pt}
     \fitmath{6.0cm}{\begin{array}{l}\text{which holds for all values of the parameters considered}\\ \text{here.}\end{array}}
   \end{minipage}}{\badtag{two blocks}}
\caption{A selection that includes a line of prose above and below the formula, with the transcription each recognizer returned inside OpenMathpix, typeset from the returned LaTeX string without edits. screen2tex returns one array with the formula on its own row, while TexTeller~3.0 ends display math after the formula and opens a second block, which no longer forms one expression.}
\label{fig:prose-example}
\end{figure}

\roomfor{8.5cm}
\paragraph{Loose selections and whole-screen captures.} Finally, we placed 15 of the formulas at unchanged size on white canvases two, four, and eight times their width and height, and on otherwise empty 1920$\times$1080 and 3840$\times$2160 screens, where the formula covers between 0.05\% and 0.35\% of the 4K frame. screen2tex reads all 90 captures correctly, including every one of the 30 whole-screen captures (Figure~\ref{fig:screen-example}). Foreground cropping (Section~\ref{sec:system}) discards the empty frame before the image is resized, so the full pixel budget lands on the formula no matter how generously the rectangle was drawn.

\begin{figure}[!htbp]
\color{s2tnew}\captionsetup{font={small,color=s2tnew}}
\small
\caprow{{\setlength{\fboxsep}{0pt}\setlength{\fboxrule}{0.4pt}\fcolorbox{gray}{white}{\includegraphics[width=6.0cm]{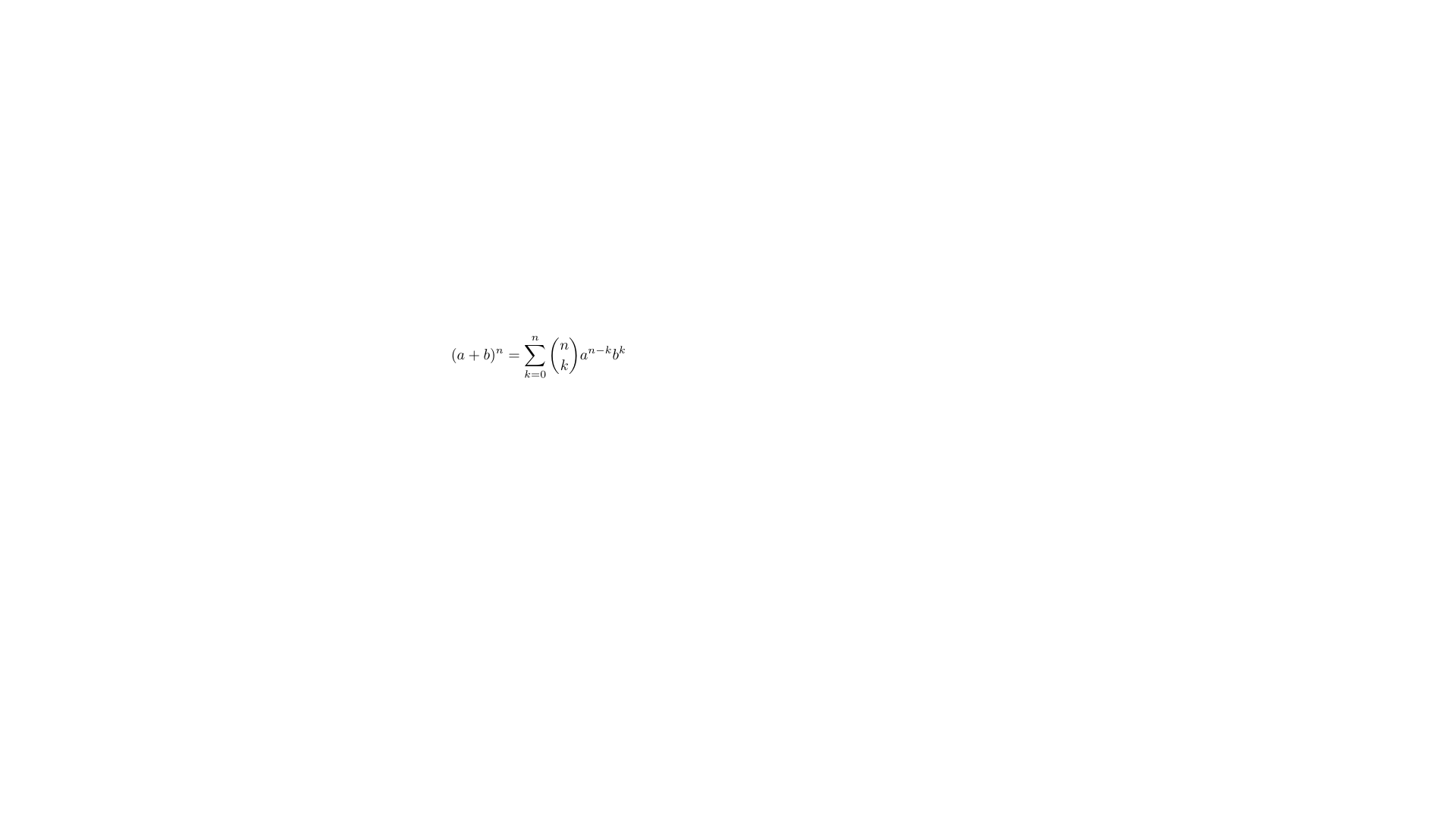}}}}
  {\fitmath{6.0cm}{(a+b)^{n}=\sum_{k=0}^{n}{\binom{n}{k}}a^{n-k}b^{k}}}{\goodtag{correct}}
  {\fitmath{6.0cm}{(a+b)^{n}=\sum_{k=0}^{n}\binom{n}{k}a^{n-k}b^{k}}}{\goodtag{correct}}
\caption{A selection that is a whole 1920$\times$1080 screen, with the transcription each recognizer returned inside OpenMathpix, typeset from the returned LaTeX string without edits. The formula covers 1.0\% of the otherwise empty capture and both recognizers read it correctly.}
\label{fig:screen-example}
\end{figure}

\paragraph{Outputs that compile as returned.} The same care for the user's next step shows in the strings themselves. Of the 1,200 outputs on the UniMER-Test sample, 98.8\% of those from screen2tex compile under pdfLaTeX with only \texttt{amsmath} and \texttt{amssymb} loaded, against 95.0\% for TexTeller~3.0, most of whose failures use commands that need further packages, such as \cmd{upchi}, \cmd{mathscr}, and \cmd{coloneqq} (Table~\ref{tab:app-accuracy}). Across the conditions that separate a real capture from a benchmark image, screen2tex is the recognizer that holds up in every one. It reads dark-theme captures that TexTeller~3.0 cannot read at all, strips the equation number from two numbered captures in three where TexTeller~3.0 keeps every one, returns a single well-formed expression more often when prose is caught in the selection, and is indifferent to how much of the screen surrounds the formula, all at the sub-second CPU latency of Table~\ref{tab:r1}.
\endgroup

\FloatBarrier

\section{Conclusion}
\label{sec:conclusion}

We presented screen2tex, a local formula recognition cascade pairing a 104.4M-parameter INT8 ONNX CPU student with an optional on-device multimodal LLM teacher under a fixed deadline. Trained on a unified offline data engine, the standalone student achieves 0.51\,s p95 laptop CPU latency, delivers strong typeset accuracy, and surpasses much larger open multimodal LLMs across every public handwriting benchmark, with GPU escalation lifting accuracy further. \new{Inside the desktop application it stays accurate on dark-theme, numbered, and loosely selected captures, the conditions under which formulas are actually captured from a screen.} Alongside our render-exact metric, GRPO analysis, and leakage audit, both quantized student checkpoints are released openly on Hugging Face with open-source OpenMathpix integration.

\clearpage
\setlength{\bibsep}{2.8pt}
\bibliographystyle{plainnat}
\bibliography{references}

\clearpage
\beginappendix
\section{Extended Per-Split Results and Stratified Analysis}
\label{app:tables}

\begin{figure}[htbp]
\centering
\includegraphics[width=0.90\linewidth]{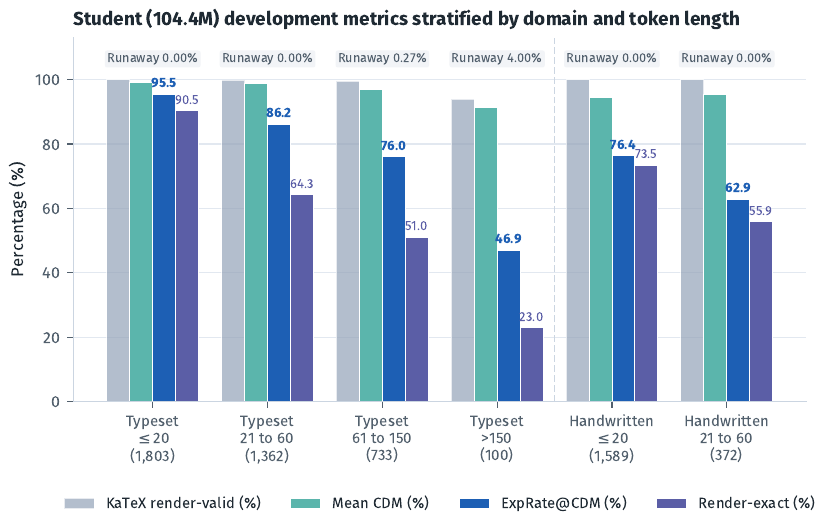}
\caption{Deployment inference pipeline metrics for the shipped 104.4M student on the development sets stratified by domain and token length (combining synthetic typeset and real arXiv page sets for typeset buckets). High KaTeX render validity and mean CDM hold across all strata, with runaway generation rates annotated above each bucket.}
\label{fig:app-buckets}
\end{figure}

\begin{figure}[htbp]
\centering
\includegraphics[width=0.90\linewidth]{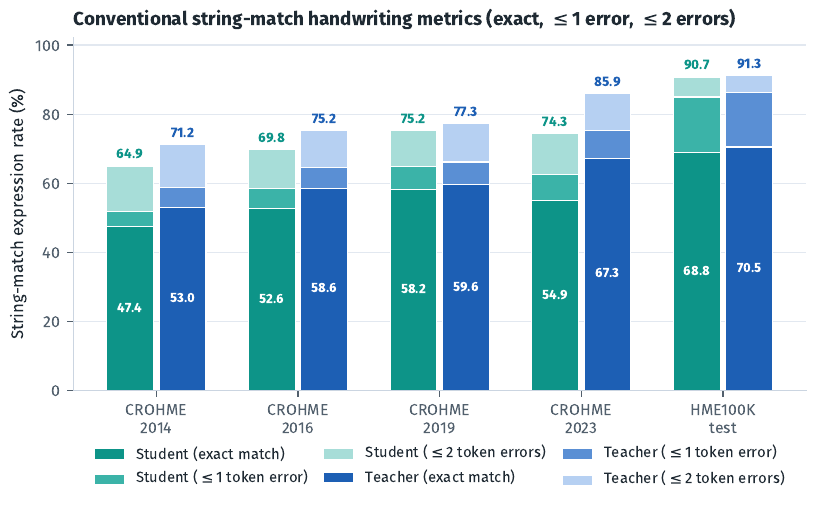}
\caption{Conventional string-match expression rates (exact normalized match, $\le 1$ token error, and $\le 2$ token errors) on public handwriting benchmarks for the 104.4M student (teal) and Q8\_0 teacher (blue). Because screen2tex emits unified canonical LaTeX rather than dataset-specific macro dialects, string-based exact match reflects convention differences alongside visual recognition, whereas \expcdm{} (Table~\ref{tab:public}) provides the convention-invariant comparison.}
\label{fig:app-conventional}
\end{figure}

This appendix archives detailed per-split statistical evaluations supporting Section~\ref{sec:results}. Table~\ref{tab:app-public} lists \expcdm{} with paired bootstrap 95\% confidence intervals, GPU escalation rates, and live GPU-assisted cascade p95 latency across every public benchmark split. Figure~\ref{fig:app-buckets} visualizes multi-metric student performance stratified by domain and token length on the development sets, and Figure~\ref{fig:app-conventional} reports conventional string-match handwriting expression rates at exact, $\le 1$ token error, and $\le 2$ token error tolerances.

\begin{table}[htbp]
\centering
\footnotesize
\setlength{\tabcolsep}{2.3pt}
\begin{tabular}{@{}lr>{\columncolor{s2tband}}r>{\columncolor{s2tband}}r>{\columncolor{s2tband}}rrrrr@{}}
\toprule
\textbf{Benchmark} & $n$ & \textbf{Student} & \textbf{Teacher} & \textbf{Cascade} & \textbf{Casc.\ $-$ Stu.} & \textbf{Casc.\ $-$ Tea.} & \textbf{Escalated} & \textbf{GPU p95 (s)} \\
\midrule
CROHME 2014 & 981 & 84.20 & 86.14 & 86.95 & $+2.75$ \ci{+1.02}{+4.49} & $+0.82$ \ci{-0.71}{+2.45} & 27.6\% & 0.36 \\
CROHME 2016 & 1,147 & 84.05 & 83.35 & 84.92 & $+0.87$ \ci{-0.61}{+2.35} & $+1.57$ \ci{+0.09}{+2.96} & 22.8\% & 0.35 \\
CROHME 2019 & 1,199 & 84.57 & 85.24 & 86.57 & $+2.00$ \ci{+0.42}{+3.50} & $+1.33$ \ci{-0.17}{+2.92} & 23.9\% & 0.36 \\
CROHME 2023 & 2,300 & 79.43 & 82.91 & 82.91 & $+3.48$ \ci{+2.43}{+4.57} & $+0.00$ \ci{-1.22}{+1.13} & 20.1\% & 0.38 \\
CROHME, pooled & 5,627 & 82.30 & 84.06 & 84.81 & $+2.51$ \ci{+1.79}{+3.22} & $+0.75$ \ci{+0.04}{+1.46} & 22.8\% & 0.36 \\
HME100K test & 24,607 & 70.61 & 72.14 & 72.81 & $+2.20$ \ci{+1.91}{+2.49} & $+0.67$ \ci{+0.28}{+1.05} & 16.6\% & 0.23 \\
UniMER HWE & 6,332 & 77.13 & 77.95 & 79.22 & $+2.08$ \ci{+1.48}{+2.68} & $+1.26$ \ci{+0.51}{+2.04} & 17.7\% & 0.23 \\
MathWriting test & 7,644 & 70.07 & 68.89 & 71.65 & $+1.58$ \ci{+1.03}{+2.15} & $+2.76$ \ci{+1.98}{+3.55} & 19.5\% & 0.22 \\
\midrule
UniMER SPE & 6,762 & 91.82 & 85.46 & 88.57 & $-3.25$ \ci{-3.85}{-2.68} & $+3.11$ \ci{+2.59}{+3.64} & 37.0\% & 0.42 \\
UniMER CPE & 5,916 & 64.76 & 71.59 & 74.05 & $+9.30$ \ci{+8.00}{+10.62} & $+2.47$ \ci{+2.05}{+2.91} & 80.6\% & 1.45 \\
UniMER SCE & 4,740 & 81.96 & 83.97 & 84.96 & $+3.00$ \ci{+2.17}{+3.84} & $+0.99$ \ci{+0.49}{+1.50} & 48.9\% & 0.22 \\
UniMER typeset, pooled & 17,418 & 79.95 & 80.34 & 82.66 & $+2.71$ \ci{+2.16}{+3.25} & $+2.31$ \ci{+2.03}{+2.61} & 55.1\% & 0.99 \\
\bottomrule
\end{tabular}
\caption{Detailed per-split comparison of our three tiers on public test benchmarks, reporting \expcdm{} (\%) across items scored by all three systems, paired bootstrap 95\% confidence intervals, escalation fractions, and live GPU-assisted cascade p95 latency. Because pooling restricts to jointly scored items, rates can differ in the second decimal from Table~\ref{tab:public}. Live GPU p95 latency is measured over 500 sampled items per split repeated three times, with pooled rows weighted by split size. Student outputs include deterministic KaTeX repair while confidence scoring inspects raw outputs.}
\label{tab:app-public}
\end{table}

\end{document}